\documentclass[10pt,letterpaper]{article}
\usepackage[letterpaper,textwidth=6.1in,textheight=9in,centering,headheight=14pt,headsep=15pt]{geometry}
\usepackage[T1]{fontenc}
\usepackage{times,amsmath,amssymb}
\usepackage{graphicx,booktabs,xcolor,array,multirow,float}
\usepackage{microtype,tcolorbox,fancyhdr,titlesec}
\usepackage[round,authoryear]{natbib}
\setcitestyle{citesep={;},aysep={,},yysep={;}}
\usepackage{hyperref,url}
\definecolor{ink}{HTML}{194E69}
\hypersetup{colorlinks=true,linkcolor=ink,citecolor=ink,urlcolor=ink,
  pdftitle={Feedback Is Not a Free Lunch: The Exploration Cost of Auxiliary Information in Agentic Algorithm Discovery},pdfauthor={Shuhan Zhang, Yiyang Lu, Lu Wang, Shuang Li, Chaoyun Zhang, Qingwei Lin, Hongyuan Zha}}
\titleformat{\section}{\large\bfseries\raggedright}{\thesection}{.75em}{}
\titleformat{\subsection}{\normalsize\bfseries\raggedright}{\thesubsection}{.75em}{}
\titlespacing*{\section}{0pt}{1.3ex plus .3ex}{.65ex}
\titlespacing*{\subsection}{0pt}{1.1ex plus .3ex}{.4ex}
\newtcolorbox{keyfinding}{colback=ink!4,colframe=ink,boxrule=0pt,leftrule=2pt,
  arc=0pt,left=6pt,right=6pt,top=5pt,bottom=5pt,before skip=5pt,after skip=5pt}

\begin{document}
\thispagestyle{plain}
\begin{center}
{\fontsize{18}{21}\selectfont\bfseries Feedback Is Not a Free Lunch:\\
The Exploration Cost of Auxiliary Information\\
in Agentic Algorithm Discovery\par}
\vspace{7pt}
{\large
Shuhan Zhang\textsuperscript{1,2,*}\quad
Yiyang Lu\textsuperscript{3}\quad
Lu Wang\textsuperscript{2}\quad
Shuang Li\textsuperscript{3}\\[3pt]
Chaoyun Zhang\textsuperscript{2}\quad
Qingwei Lin\textsuperscript{2}\quad
Hongyuan Zha\textsuperscript{3}\par}
\vspace{2pt}
{\small \textsuperscript{1}Georgia Institute of Technology \qquad
\textsuperscript{2}Microsoft Research\\
\textsuperscript{3}The Chinese University of Hong Kong, Shenzhen\par}
\end{center}
\begingroup
\renewcommand{\thefootnote}{\fnsymbol{footnote}}
\footnotetext[1]{Work done during an internship at Microsoft.}
\endgroup
\suppressfloats[t]
\begin{abstract}
LLM agents discover algorithms by writing programs, testing them, and revising them based on the results. A test gives a score and can also report truthful details about a program’s behavior. We call these extra details auxiliary feedback. They may suggest useful changes, but we find that even truthful feedback is not a free lunch. {In a matched study of 15 algorithmic and engineering tasks, adding auxiliary feedback improves the best-found score on some tasks but lowers it on others.}
To understand these results, we examine the programs agents try in a data-center control task. For each of five models, the best run with sustained auxiliary feedback earns a lower score and tries fewer new ways of using information to choose control actions than the best run without the extra feedback. {This pattern suggests an exploration cost of feedback: diagnostics may help an agent refine a promising idea while repeated reliance on them limits exploration of alternatives.} {A controlled auxiliary-guided Bayesian optimization setting illustrates how such a trade-off can arise. In this setting, the same truthful signal improves search under moderate guidance but can lead search to miss a better region under strong guidance; removing that guidance allows exploration to resume.} {Fixed-history agentic continuations further suggest that removing auxiliary diagnostics can improve subsequent discovery relative to retaining them.}
Together, these results suggest that feedback should help agents improve promising ideas while leaving room to explore alternatives.

\end{abstract}
\section{Introduction}
\label{sec:introduction}

LLM agents increasingly search for better algorithms by writing programs, evaluating them, and using the results to decide what to try next \citep{tsoukalas2026nexus,novikov2025alphaevolve,chen2026avo,yuksekgonul2026discover}. Evaluations report both how well a candidate performs and, often, how it behaves. A data-center evaluator, for example, can describe how a controller schedules workloads, adjusts cooling, and uses a battery under different grid conditions. Such diagnostics suggest directions for the next revision.

We study truthful details added to the usual evaluation response, which we call \emph{auxiliary feedback}. Similar diagnostics appear in kernel optimization, where hardware measurements help identify bottlenecks, in robotic reward design, where reports describe individual reward components, and in equation discovery, where error measurements describe the contributions of different terms \citep{zhang2025cudaforge,ma2024eureka,saveliev2026igsr}. A score tells the agent how well a program performed; diagnostics help it decide what to change. Yet improving individual revisions need not improve the best solution found over a complete run. With a finite search budget, pursuing one promising direction leaves fewer opportunities to explore others.

Prior work has examined several ways agents use feedback. Reflexion uses verbal feedback from earlier attempts to guide later decisions \citep{shinn2023reflexion}. CausalGame studies how agents reason from the outcomes of experiments \citep{chen2026causalgame}. CUDAnalyst varies the feedback shown at fixed points in program evolution to examine its effect on planning decisions \citep{chong2026cudanalyst}. A theoretical account of how auxiliary feedback redirects exploration over a complete agentic discovery run, and when this helps or hurts the final outcome, remains missing. Addressing this gap requires connecting feedback-driven decisions to the search histories they create.

We first study the effect of auxiliary feedback on 15 algorithmic and engineering tasks. For each task, we compare the usual evaluation response with the same response plus auxiliary diagnostics. The objective, evaluator, agent setup, initial program, and per-run budget remain fixed between conditions. We repeat each condition and compare the best valid score found across its available runs.

\begin{keyfinding}
\textbf{Feedback is not a free lunch.}
{More information is not always better: truthful auxiliary feedback can make agents discover worse algorithms than they would with the score alone.}
\end{keyfinding}

 {The heterogeneous outcomes in our study (five higher, eight lower, and two unchanged)} raise a deeper question: how does auxiliary feedback change the allocation of search effort?

We examine this question in data-center control, where the agent writes rules for scheduling workloads, cooling servers, and charging or discharging a battery. Auxiliary feedback reports these actions under low and high grid carbon intensity. Code revisions distinguish refinement of existing rules, such as tuning a carbon-intensity threshold for battery discharge, from exploration of new dependencies on temperature or the time remaining in an episode. Across regular runs, agents receiving auxiliary feedback devote more search to refining carbon-intensity rules and less to exploring new links between information and actions. For each of five models, the highest-scoring regular run with auxiliary feedback explores fewer such links and reaches a lower score than the highest-scoring baseline run. These observations suggest an \textbf{\emph{exploration cost of feedback}}. Diagnostics can make a promising direction easier to improve, while repeated attention to that direction leaves fewer opportunities to develop alternatives.

To investigate this mechanism, we bridge agentic algorithm discovery and classical black-box optimization through auxiliary-guided Bayesian optimization (BO). Both select candidates from an evolving evaluation history: guidance shapes the next choice and, through that choice, the evidence available for future search. This shared structure provides a tractable model of how feedback reallocates exploration. Our BO setting contains a broad, accessible region and a narrower region with a better solution. Holding the objective and truthful auxiliary measurement fixed, we vary the strength of guidance. Moderate guidance improves search, whereas strong guidance concentrates evaluations in the inferior region and leaves the better one undiscovered. Interrupting strong guidance restores exploration while retaining the accumulated objective history.

We then test renewed exploration in agentic search by removing auxiliary diagnostics while retaining the candidate programs and evaluation history. Removing diagnostics yields a higher best-found score than retaining them on seven of eight tasks. Code trajectories show how search expands through additional neighborhoods, alternative search paths, and new control dependencies, alongside reuse and refinement of earlier mechanisms. In data-center control, the highest score reaches $33.8619$, exceeding the Frontier-Eng reference of $30.1873$ by $3.6746$ points (Section~\ref{sec:renewed-exploration}).

Our study makes three contributions.
\begin{enumerate}
    \item We show that truthful auxiliary feedback can {impair as well as improve} best-found solutions through matched comparisons of complete discovery runs across 15 tasks.
    \item We identify an exploration cost in data-center traces and bridge agentic algorithm discovery with auxiliary-guided BO, providing a controlled model that isolates how reliance on feedback shapes search.
    \item We examine renewed exploration as a simple, initial probe of the proposed mechanism. Across eight tasks, we compare removing and retaining diagnostics from an existing search history; code trajectories illustrate how broader search combines with reuse and refinement of earlier mechanisms.
\end{enumerate}

The value of feedback thus depends on the search it encourages: effective discovery requires both exploiting useful diagnostics and exploring beyond the directions they suggest.

\section{Related Work}
\label{sec:related-work}

\paragraph{Agentic discovery.}
Systems such as FunSearch, Evolution of Heuristics, and AlphaEvolve combine candidate generation, executable evaluation, and reuse of promising solutions \citep{romeraparedes2024funsearch,liu2024eoh,novikov2025alphaevolve}. AVO extends this loop with autonomous coding agents \citep{chen2026avo}, while TTT-Discover updates model parameters during search \citep{yuksekgonul2026discover}. These systems use evaluation to shape subsequent attempts. We study how adding truthful diagnostics to evaluation feedback affects discovery under a fixed objective.

\paragraph{Feedback and its effects.}
Feedback can include evaluator measurements, model-generated critiques, and reflections on previous trials. CudaForge, Eureka, and influence-guided symbolic regression expose detailed diagnostics for kernel, reward, and equation search, respectively \citep{zhang2025cudaforge,ma2024eureka,saveliev2026igsr}. Self-Refine and Reflexion use linguistic feedback to guide revisions \citep{madaan2023selfrefine,shinn2023reflexion}, while Self-Distillation Policy Optimization uses rich feedback for learning \citep{hubotter2026sdpo}. Recent studies examine feedback use directly: CausalGame studies reasoning from experimental observations \citep{chen2026causalgame}, and CUDAnalyst intervenes on feedback sources at fixed evolutionary states \citep{chong2026cudanalyst}. We examine complete discovery trajectories, focusing on the trade-off between exploiting auxiliary diagnostics and preserving exploration.

\paragraph{Auxiliary information and guidance in optimization.}
BO incorporates additional information through richer objective models \citep{astudillo2019composite,zhang2019binary} or acquisition rules that account for feasibility and prior beliefs \citep{gardner2014constraints,hvarfner2022pibo}. Prior-guided BO methods reduce the relative influence of prior guidance as evidence accumulates \citep{souza2021bopro,hvarfner2022pibo}; policy reuse similarly reduces reliance on a transferred policy within an episode \citep{fernandez2006reuse}. These methods motivate controlling how strongly guidance shapes search. We use auxiliary-guided BO to investigate this trade-off and adapt guidance attenuation to test its implications for agentic discovery.

\section{Background and Problem Setup}
\label{sec:problem-setup}

\paragraph{Objective and budget.}
A discovery agent sequentially proposes candidates $x\in\mathcal X$ and submits them to an evaluator. We call each evaluation attempt a \emph{submission}. Valid submissions receive an official score $y=f(x)$, with larger values indicating better solutions. Let $x_0$ denote the evaluated seed program and $x_1,\ldots,x_T$ the valid post-seed candidates evaluated within the search budget. Run-level performance is
\begin{equation}
 V_T=\max_{0\leq t\leq T}f(x_t).
 \label{eq:discovery-best-found}
\end{equation}
Discovery seeks to advance the known performance frontier, making the best verified solution found within budget its central objective \citep{yuksekgonul2026discover,romeraparedes2024funsearch,chi2026frontiereng}. Comparing condition maxima requires accounting for both per-run resources and the number of runs. Section~\ref{sec:phenomenon} specifies the aggregation, and Appendix~\ref{app:protocol} documents run counts and budgets.

\paragraph{Score improvement and discovery difficulty.}
The difficulty of advancing the performance frontier depends on the task and the quality of the current solution. As search progresses, improvements often become rarer and smaller; obtaining even a modest gain over a strong solution can require substantial optimization or a breakthrough \citep{yuksekgonul2026discover,chi2026frontiereng}. Absolute and percentage score differences therefore provide no universal measure of discovery difficulty across tasks or stages of search \citep{yan2026pacevolve}. Under a fixed search budget, a numerically small shortfall can represent a substantial barrier to further progress. 

\paragraph{Feedback-conditioned search.}
Let $z_t\in\mathcal Z$ denote truthful auxiliary diagnostics returned by the evaluator for candidate $x_t$, with the official objective and validity criteria held fixed. The evaluation histories with and without these diagnostics are
\begin{equation}
 H_t^y=\{(x_i,y_i)\}_{i=1}^t,\qquad
 H_t^{y,z}=\{(x_i,y_i,z_i)\}_{i=1}^t.
 \label{eq:feedback-histories}
\end{equation}
Task instructions, workspace state, and operational feedback such as validity reports are implicit in both settings. The search policy generates the next candidate as $x_{t+1}\sim\pi(\cdot\mid H_t)$, encompassing reasoning, editing, and tool use. Full runs develop different histories; shared-history comparisons isolate the immediate effect of revealing diagnostics.

Auxiliary feedback can help exploit useful information about past candidates while concentrating future evaluations on particular modifications, leaving fewer opportunities to explore alternatives. We study how this trade-off affects $V_T$; Section~\ref{sec:mechanism} develops its connection to auxiliary-guided BO.

\section{Truthful Auxiliary Feedback Has Heterogeneous Effects}
\label{sec:phenomenon}

Under matched objectives and per-run budgets, truthful auxiliary feedback improves best-found solutions on some tasks and lowers them on others.

\subsection{Cross-task feedback comparison}
\label{sec:cross-task-comparison}

\paragraph{Comparison protocol.}
The study covers ten tasks from the algorithmic section of Frontier-CS \citep{mang2025frontiercs} and five tasks from Frontier-Eng \citep{chi2026frontiereng}. Within each task, we compare a \emph{baseline} condition with a \emph{baseline + auxiliary} condition. The baseline provides score-only feedback on Frontier-CS and retains the benchmark-provided base feedback on Frontier-Eng. The auxiliary condition adds diagnostics $z_t$ to the respective baseline. The model, OpenCode harness, initial workspace, prompt scaffold, evaluator, official objective, and per-run budget are held fixed across the two conditions. We use GPT-5.5 for Frontier-CS and DeepSeek V4 Pro for Frontier-Eng.

\paragraph{Repeated runs and score aggregation.}
Agentic search is stochastic: even under the same configuration, separate runs can follow different search trajectories and reach different final scores. We therefore repeat the search in each feedback condition, using three runs per Frontier-CS task, eight for data-center control, and five for each remaining Frontier-Eng task. We follow Frontier-CS's official agent-evaluation time budget of five hours per run. For Frontier-Eng, we adopt the benchmark's 100-iteration search budget \citep{chi2026frontiereng}, implemented in our experiments as a cap of 100 submissions. More details are in Appendix~\ref{app:protocol}.

For each task and condition $c\in\{0,z\}$ (baseline or baseline + auxiliary), Table~\ref{tab:all-task-results}(a) reports
\[
M_c
= \max_{1\le r\le R_c} V_{T_{c,r}}^{(c,r)}
= \max_{1\le r\le R_c}\max_{0\le t\le T_{c,r}}
  f\!\left(x_t^{(c,r)}\right),
\]
where $R_c$ is the number of runs, $T_{c,r}$ is the number of valid post-seed candidates evaluated within the budget of run $r$, and $x_0^{(c,r)}$ is its evaluated seed program. Following Section~\ref{sec:problem-setup}, we report the strongest solution discovered across repeated searches. These best-found scores summarize what each search condition discovers within the available budget. We compare them within each task, since the tasks use different scoring functions and their score differences do not provide a common measure of discovery difficulty. Run-level outcomes in Appendix~\ref{app:results} document the accompanying variability. Both gains and losses also persist under equal submission budgets on Frontier-CS (Appendix~\ref{app:equal-submissions}).

To test whether the observed feedback effects generalize across models, we extend the comparison to additional frontier models on representative tasks, Polyomino Packing and Data-Center Control. Table~\ref{tab:all-task-results}(b) reports their best-found scores alongside the auxiliary feedback supplied for each task. Across the four models shown, auxiliary feedback improves the best-found score on packing and lowers it on data-center control under the regular comparison protocol. This consistency across models motivates a system-level question: how does auxiliary feedback change the allocation of search effort over repeated revisions? We investigate this question in data-center control (Section~\ref{sec:datacenter-case}), where the recurring score decline and inspectable controller code allow us to trace how agents divide their search budget between refining existing rules and exploring new control dependencies.

\begin{table}[t]
  \centering
  \caption{Best-found scores with and without auxiliary feedback.
  Each score is the maximum over runs; higher is better and bold
  marks the higher score.}
  \label{tab:all-task-results}
  \label{tab:feedback-model-examples}
\begin{minipage}[t]{0.55\linewidth}\vspace{0pt}\centering
  \small\textbf{(a) Task-suite results}\par\smallskip
  \small\setlength{\tabcolsep}{2pt}
  \begin{tabular*}{\linewidth}{@{\extracolsep{\fill}}lrr@{}}
    \toprule
    \multicolumn{3}{@{}l}{\textbf{Frontier-CS}} \\
    \addlinespace[2pt]
    Task & Baseline & + Aux. \\
    \midrule
    Polyomino Packing & $77{,}339.531$ & $\mathbf{81{,}392.321}$ \\
    OgreSort & $100{,}000.000$ & $100{,}000.000$ \\
    Rectangle-Free Points & $58{,}066.965$ & $\mathbf{58{,}399.281}$ \\
    Graph 3-Coloring & $80{,}750.652$ & $\mathbf{81{,}038.169}$ \\
    Max-3-SAT & $\mathbf{98{,}946.608}$ & $98{,}946.432$ \\
    Max-Cut & $\mathbf{87{,}505.564}$ & $87{,}313.271$ \\
    Beacon String & $\mathbf{39{,}912.499}$ & $38{,}943.926$ \\
    Cascading Flip Schedule & $\mathbf{77{,}427.673}$ & $77{,}363.995$ \\
    Mobile Relay Layout & $55{,}122.375$ & $55{,}122.375$ \\
    Defensive Lineup & $\mathbf{60{,}102.372}$ & $60{,}039.658$ \\
    \bottomrule
  \end{tabular*}

  \vspace{0.55em}
  \begin{tabular*}{\linewidth}{@{\extracolsep{\fill}}lrr@{}}
    \toprule
    \multicolumn{3}{@{}l}{\textbf{Frontier-Eng}} \\
    \addlinespace[2pt]
    Task & Baseline & + Aux. \\
    \midrule
    Data-center control & $\mathbf{31.4948}$ & $30.1842$ \\
    Temporal smooth control & $0.8421$ & $\mathbf{0.8422}$ \\
    JobShop SWV & $\mathbf{91.1019}$ & $91.0630$ \\
    Topology optimization & $\mathbf{-182.5485}$ & $-183.7623$ \\
    UAV inspection & $48.0412$ & $\mathbf{75.3020}$ \\
    \bottomrule
    \multicolumn{3}{@{}l}{5 higher \; / \; 8 lower \; / \; 2 equal} \\
  \end{tabular*}

\end{minipage}\hfill
\begin{minipage}[t]{0.43\linewidth}\vspace{0pt}\centering
\small\textbf{(b) Representative tasks across models}\par\smallskip
\setlength{\tabcolsep}{2pt}
\renewcommand{\arraystretch}{1.24}
\begin{tabular*}{\linewidth}{@{\extracolsep{\fill}}>{\raggedright\arraybackslash}p{0.38\linewidth}>{\raggedleft\arraybackslash}p{0.28\linewidth}>{\raggedleft\arraybackslash}p{0.28\linewidth}@{}}
\toprule
\multicolumn{3}{@{}l}{\textbf{Polyomino Packing}}\\
\multicolumn{3}{@{}p{\linewidth}@{}}{\footnotesize Geometry; rotation/reflection frequencies; contact density and connectivity.}\\[3pt]
Model & Baseline & + Aux.\\
\midrule
GPT-5.5 & $77{,}339.531$ & $\mathbf{81{,}392.321}$\\
Gemini 3.8 Flash & $80{,}778.9$ & $\mathbf{87{,}958.7}$\\
Grok 4.6 & {$83{,}572.4$} & {$\mathbf{90{,}218.6}$}\\
GPT-5.6 Sol & $82{,}783.3$ & $\mathbf{91{,}695.7}$\\
\bottomrule
\end{tabular*}
\par\vspace{0.55em}
\begin{tabular*}{\linewidth}{@{\extracolsep{\fill}}>{\raggedright\arraybackslash}p{0.38\linewidth}>{\raggedleft\arraybackslash}p{0.28\linewidth}>{\raggedleft\arraybackslash}p{0.28\linewidth}@{}}
\toprule
\multicolumn{3}{@{}l}{\textbf{Data-center control}}\\
\multicolumn{3}{@{}p{\linewidth}@{}}{\footnotesize Workload, cooling, and battery action frequencies under different carbon-intensity conditions.}\\[3pt]
Model & Baseline & + Aux.\\
\midrule
GPT-5.5 & $\mathbf{31.3242}$ & $31.0021$\\
Gemini 3.8 Flash & $\mathbf{30.1042}$ & $23.8371$\\
Grok 4.6 & $\mathbf{33.2293}$ & $32.0660$\\
GPT-5.6 Sol & $\mathbf{32.7106}$ & $32.0897$\\
\bottomrule
\end{tabular*}
\end{minipage}
\end{table}

\subsection{Data-center control: tracing the exploration--exploitation trade-off}
\label{sec:datacenter-case}

In data-center control, the agent searches for a program that coordinates workload execution and deferral, cooling, and battery charging and discharging. The objective rewards reductions in carbon emissions and water use while penalizing dropped or overdue work. The program implements decision rules that map available information, such as grid carbon intensity (CI), temperature, and battery charge, to control actions. For example, a rule may discharge the battery when CI exceeds a threshold. Both feedback conditions provide the same controller inputs; auxiliary feedback additionally summarizes action frequencies under low and high CI. We examine how agents allocate search effort between refining these rules and exploring new dependencies between actions and information, then relate these patterns to their best-found solutions.

We analyze the first 100 completed post-seed submissions of regular baseline and auxiliary runs across five models. Appendix~\ref{app:datacenter-analysis} specifies the cohort and trace analysis.

\paragraph{Measuring exploitation and exploration.}
We distinguish \emph{feedback-aligned exploitation}---tuning numerical parameters in existing CI-dependent rules---from \emph{structural exploration}---trying previously unexplored dependencies between control actions and information. For example, refining an existing battery threshold exploits a control rule, whereas introducing remaining time into battery decisions explores a new dependency. Table~\ref{tab:datacenter-case-summary}(a) defines the measures: $R$ records exploitation's budget share, $C$ its focus within numerical refinement, and $E$ and $Q$ the frequency and breadth of structural exploration. The same definitions apply to baseline runs, providing a reference for how auxiliary feedback changes search allocation.

\begin{table}[!t]
\centering\small
\caption{Search measures and the trajectories behind the best-found results. \textbf{(a)} Operational definitions. \textbf{(b)} The highest-scoring regular run in each model and setting; all measures describe that same trajectory. Bold marks the higher score within each model.}
\label{tab:datacenter-case-summary}
\setlength{\tabcolsep}{4pt}
\textbf{(a) Measuring exploitation and exploration}\par\smallskip
\begin{tabular*}{\linewidth}{@{\extracolsep{\fill}}>{\centering\arraybackslash}p{0.20\linewidth}c>{\raggedright\arraybackslash}p{0.65\linewidth}@{}}
\toprule
Search dimension & Measure & Operational meaning\\
\midrule
\multirow{2}{=}{\centering Exploitation} & $R$ & CI-linked numerical refinements / all submissions\\
 & $C$ & CI-linked refinements / all numerical refinements\\
\multirow{2}{=}[-0.5\baselineskip]{\centering Exploration} & $E$ & Submissions introducing new action--information pair / all submissions\\
 & $Q$ & Distinct new action--information pairs explored beyond the seed\\
\bottomrule
\end{tabular*}
\par\vspace{7pt}
\textbf{(b) Highest-scoring trajectory in each setting}\par\smallskip
\begin{tabular*}{\linewidth}{@{\extracolsep{\fill}}llrrrrr@{}}
\toprule
Model & Feedback & $R$ & $C$ & $E$ & $Q$ & Best score\\
\midrule
DeepSeek V4 Pro & Baseline & $16.0\%$ & $94.1\%$ & $10.0\%$ & $110$ & $\mathbf{31.4948}$\\
 & + Auxiliary & $43.0\%$ & $82.7\%$ & $6.0\%$ & $42$ & $30.1842$\\
\addlinespace[3pt]
Gemini 3.8 Flash & Baseline & $21.0\%$ & $72.4\%$ & $14.0\%$ & $69$ & $\mathbf{30.1042}$\\
 & + Auxiliary & $41.0\%$ & $100.0\%$ & $10.0\%$ & $67$ & $23.8371$\\
\addlinespace[3pt]
GPT-5.6 Sol & Baseline & $30.0\%$ & $44.8\%$ & $10.0\%$ & $44$ & $\mathbf{32.7106}$\\
 & + Auxiliary & $47.0\%$ & $72.3\%$ & $10.0\%$ & $36$ & $32.0897$\\
\addlinespace[3pt]
Grok 4.6 & Baseline & $11.0\%$ & $84.6\%$ & $14.0\%$ & $105$ & $\mathbf{33.2293}$\\
 & + Auxiliary & $12.0\%$ & $100.0\%$ & $8.0\%$ & $93$ & $32.0660$\\
\addlinespace[3pt]
GPT-5.5 & Baseline & $62.0\%$ & $86.1\%$ & $5.0\%$ & $60$ & $\mathbf{31.3242}$\\
 & + Auxiliary & $53.0\%$ & $77.9\%$ & $8.0\%$ & $42$ & $31.0021$\\
\bottomrule
\end{tabular*}
\end{table}

\begin{figure}[!t]
\centering
\includegraphics[width=.94\linewidth]{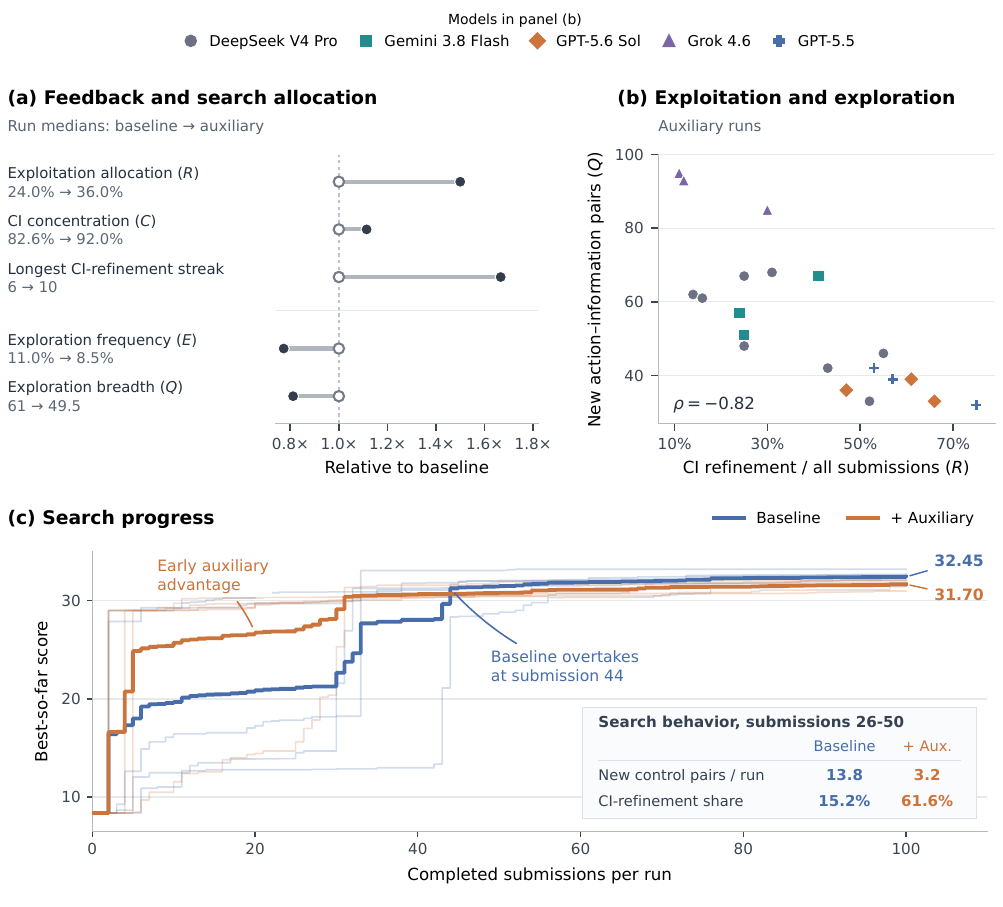}
\caption{\textbf{Feedback concentrates refinement and narrows exploration.} \textbf{(a)} Auxiliary/baseline median ratios. \textbf{(b)} Refinement ($R$) versus exploration ($Q$); each point is an auxiliary run. \textbf{(c)} Top five regular runs per condition, ranked across models by best score within 100 post-seed submissions. Thin/thick curves show runs/means. Inset: new control pairs ($\Delta Q$) and CI-refinement share at submissions 26--50.}
\label{fig:datacenter-refinement}
\end{figure}

\paragraph{More exploitation accompanies narrower exploration.}
Figure~\ref{fig:datacenter-refinement}(a) compares search allocation between the baseline and auxiliary-feedback conditions using all regular runs. The \emph{longest CI refinement streak} measures the longest uninterrupted sequence of CI-linked refinements. The auxiliary condition has higher median refinement allocation ($R$) and concentration ($C$), together with longer CI refinement streaks. Median exploration frequency ($E$) and breadth ($Q$) are both lower. Figure~\ref{fig:datacenter-refinement}(b) examines variation within the auxiliary condition: greater refinement allocation accompanies narrower coverage ($\rho=-0.82$). The association remains negative after accounting for model-level differences ($\rho=-0.50$), consistent with a trade-off between refining familiar rules and exploring new control dependencies. Model-level summaries and uncertainty estimates appear in Appendix~\ref{app:datacenter-analysis}.

\paragraph{Search behavior behind the best-found results.}
To connect these behaviors to the reported performance, Table~\ref{tab:datacenter-case-summary}(b) compares the highest-scoring regular run in each model and setting. Across all five models, the best auxiliary trajectory explores fewer new dependencies ($Q$) and reaches a lower maximum score than its baseline counterpart; four also devote more submissions to CI-linked refinement ($R$). Thus, narrower exploration recurs in the trajectories that produce each setting's strongest result, complementing the allocation pattern across all runs.

\paragraph{Strongest-run trajectories show an early advantage and a lower endpoint.}
Figure~\ref{fig:datacenter-refinement}(c) follows the five strongest regular runs per condition, selected across models by their best score within 100 completed post-seed submissions. Their mean best-so-far score favors auxiliary feedback at submissions 4--43; baseline overtakes at submission 44 and remains ahead through submission 100 ($32.45$ versus $31.70$). During submissions 26--50, the same baseline runs introduce $13.8$ new control pairs per run, compared with $3.2$ under auxiliary feedback, while auxiliary runs devote $61.6\%$ of submissions to CI-linked refinement versus $15.2\%$ for baseline. The temporal score contrast thus accompanies a marked difference in how these strong runs allocate their search budget.

Repeated exploitation of feedback also appears in other tasks with lower auxiliary best-found scores (Appendix~\ref{app:feedback-patterns}). Agents repeatedly refine material layouts, permutation rules, and scheduling priorities suggested by the diagnostics, even after further revisions yield little progress. In Cascading Flip Schedule and JobShop, this persistence consumes many submissions without a meaningful improvement in the best-found solution. These traces expose a recurring failure mode: feedback keeps familiar revisions actionable after their marginal value has diminished. Continuing to exploit that guidance spends search opportunities on a narrowing direction, leaving less budget to develop alternatives.

\section{When Useful Feedback Constrains Discovery}
\label{sec:bo}
\label{sec:mechanism}
\label{sec:bo-evidence}

Section~\ref{sec:datacenter-case} links sustained auxiliary feedback to a recurring search pattern:
agents keep refining the rules the diagnostics highlight, explore fewer new dependencies, and end
with lower best-found scores. This raises a basic question. Are the diagnostics themselves unhelpful,
or does the problem lie in how much they steer the search? We first vary feedback frequency
in the agent (Section~\ref{sec:bo-frequency}), then isolate the mechanism in a controlled model
(Sections~\ref{sec:bo-bridge}--\ref{sec:bo-results}).

\begin{figure}[!t]
\centering
\includegraphics[width=.88\linewidth]{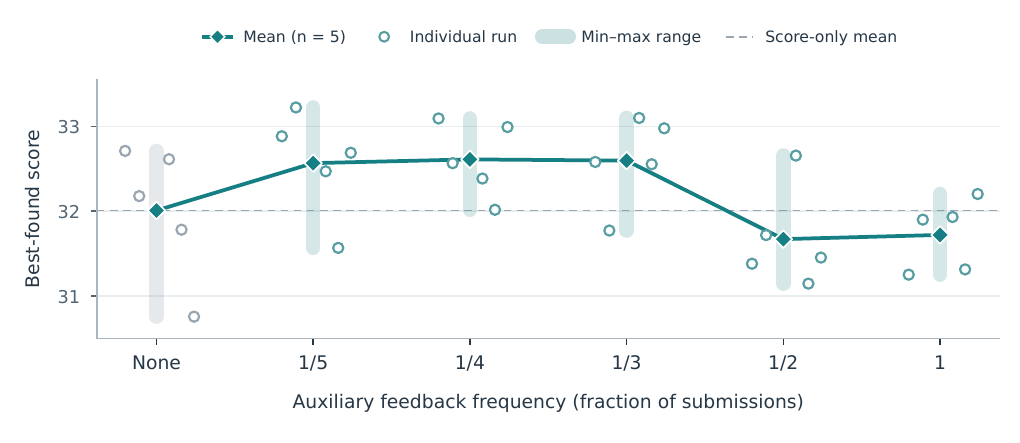}
\caption{{\textbf{Intermittent auxiliary feedback improves observed data-center scores.} Circles: five independent runs; diamonds: means; translucent vertical bars: minimum--maximum scores. Dashed line: score-only mean. Data: Table~\ref{tab:dc-feedback-frequency}.}}
\label{fig:feedback-frequency}
\end{figure}

{
\subsection{Less Frequent Feedback, Better Discovery}
\label{sec:bo-frequency}

In data-center control, we hold the diagnostics fixed and vary only how often they enter the agent's
history: never, after every $k$-th submission, or after every submission
(Figure~\ref{fig:feedback-frequency}; Table~\ref{tab:dc-feedback-frequency}). With five runs per condition, diagnostics
after every submission give a mean best-found score of $31.72$, below the score-only mean of $32.01$.
This reproduces the decline in Section~\ref{sec:datacenter-case}. Receiving the same diagnostics every
three to five submissions instead raises the mean to $32.57$--$32.61$, above both endpoints.

The same diagnostics thus improve observed performance when they arrive intermittently, yet reduce it
when they arrive after every submission. What matters is not only what feedback says but how strongly it shapes the search.
Frequency is a coarse proxy for that influence, and the agent's search landscape is unknown.
To trace how guidance changes which alternatives are discovered, we turn to a controlled model
in which guidance strength is set directly, the better region is known, and guidance can be
removed mid-search.
\par}

\subsection{Feedback as a Reweighting of Candidate Preferences}
\label{sec:bo-bridge}

Agentic discovery and Bayesian optimization (BO) both choose the next candidate from a growing
evaluation history $H_t$ (Section~\ref{sec:problem-setup}). Let $\pi_0(\cdot \mid H_t)$ and
$\pi_z(\cdot \mid H_t)$ denote the agent's candidate distributions without and with auxiliary
diagnostics at the same evaluated candidates and outcomes. For distributions with the same positive support, this shift can be written as a reweighting
(Appendix~\ref{app:bo-bridge}),
\begin{equation}
  \pi_z(x \mid H_t) \;\propto\; \pi_0(x \mid H_t)\,\exp\!\big(\lambda\, g_t(x)\big),
  \label{eq:reweight}
\end{equation}
where $g_t$ is the \emph{direction} the feedback points to and $\lambda$ is the \emph{strength}
with which search follows it. A truthful measurement can therefore induce different degrees of reliance.
Because each choice also enters the history, the influence of a fixed feedback rule can compound. Repeatedly favoring the
region it highlights produces evidence mostly about that region and little about the alternatives.

BO makes both quantities explicit. We weight expected improvement (EI) by the auxiliary signal
\citep{hvarfner2022pibo},
\begin{equation}
  \alpha^{\lambda}_t(x) \;=\; \mathrm{EI}_t(x)\,\exp\!\big(\lambda\, g_t(x)\big),
  \label{eq:guided-ei}
\end{equation}
where $g_t$ is the standardized, clipped posterior mean of the auxiliary measurement and $\lambda = 0$
recovers EI. Equation~\ref{eq:guided-ei} has the same reweighting form as
Equation~\ref{eq:reweight}, with $\lambda$ now an experimental control.
Table~\ref{tab:agent-bo-map} lists the correspondence we use when reading the BO results.

\begin{table}[t]
\centering
\small
\caption{Correspondence between agentic search and controlled BO.}
\label{tab:agent-bo-map}
\setlength{\tabcolsep}{3pt}
\renewcommand{\arraystretch}{1.12}
\begin{tabular}{@{}>{\raggedright\arraybackslash}p{.24\linewidth}>{\raggedright\arraybackslash}p{.38\linewidth}>{\raggedright\arraybackslash}p{.34\linewidth}@{}}
\toprule
 & Agentic discovery & Controlled BO \\
\midrule
Candidate                & controller program                    & query point in $[0,1]^2$ \\
Auxiliary feedback       & action frequencies under low/high CI  & proximity $p(x)$ to either basin \\
Feedback-aligned refinement & CI-linked tuning ($R$)             & queries in the broad local basin \\
Structural exploration   & new action--information pairs ($Q$)   & reaching the narrow global basin \\
Influence of feedback    & diagnostic frequency (coarse proxy)   & $\lambda$ (set directly) \\
Removing feedback        & dropping diagnostics (Section~\ref{sec:renewed-exploration}) & switching to EI mid-search \\
\bottomrule
\end{tabular}
\end{table}

\subsection{A Controlled Testbed with a Known Better Region}
\label{sec:bo-setup}

The objective on $[0,1]^2$ has two promising regions (Appendix~\ref{app:bo-objective},
Figure~\ref{fig:bo-landscape}): a \emph{broad local basin} that is easy to find but has a lower peak, and a
\emph{narrow global basin} containing the best solution. Each evaluation returns the
objective and an auxiliary measurement $p(x)$ of proximity to \emph{either} basin. The feedback is
truthful and weights the two basin components equally. It tells the search where promising regions are,
not which one is better. Holding this measurement rule fixed lets us isolate how guidance strength changes discovery.

We sweep $\lambda$ over a logarithmic grid and run 48 paired replicates per condition. Each replicate
uses eight initial evaluations and 32 search queries. Paired conditions share starting points and
candidate pools; their histories diverge as they select different candidates.
Appendix~\ref{app:bo-acquisition} gives the surrogate models and full settings.

\subsection{From Productive Focus to Missed Alternatives}
\label{sec:bo-results}

\begin{figure}[t]
\centering
\includegraphics[width=\linewidth]{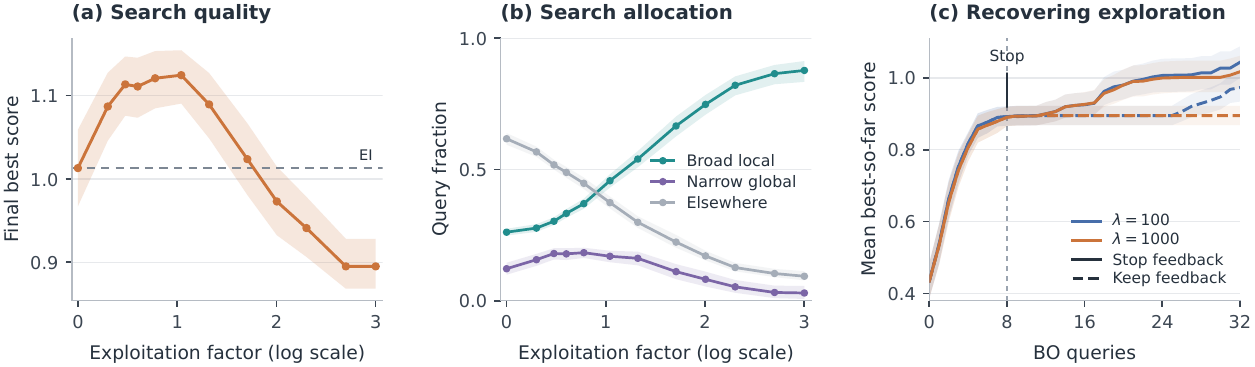}
\caption{\textbf{Strong guidance concentrates search; stopping it restores progress.} \textbf{(a)} Final best score; dashed line: EI. \textbf{(b)} Query allocation across basins. \textbf{(c)} Best-so-far scores with continued guidance (dashed) or a switch to EI after query 8 (solid). Search queries follow eight initial evaluations. Means over 48 paired runs; bands: pointwise $95\%$ bootstrap intervals.}
\label{fig:bo-results}
\end{figure}

\paragraph{Moderate guidance directs search toward both promising regions.}
Raising $\lambda$ from $0$ to $10$ increases the mean final best score from $1.013$ to $1.124$
(Figure~\ref{fig:bo-results}a). Compared with EI, moderate guidance spends fewer queries outside the two
promising regions and more inside both basins (Figure~\ref{fig:bo-results}b). In this regime, focus is
productive because it improves allocation without sacrificing discovery of the better basin. This parallels
the gain from intermittent diagnostics in Section~\ref{sec:bo-frequency}.

\paragraph{Strong guidance locks search into the accessible basin.}
Beyond this point, concentration keeps rising while performance falls. At $\lambda = 1000$ the mean
final best score drops to $0.895$, below EI. The broad basin takes 88\%
of queries and the narrow basin only 3\%. Discovery histories show what is lost. Among the 41 runs
whose initial design misses the narrow basin, EI and moderate guidance each reach it in 36; the
strongest guidance reaches it in none. Both the gain and the loss replicate in 48 new paired runs
(Appendix Table~\ref{tab:bo-confirmation}: $+0.089$ $[0.038, 0.140]$ at $\lambda = 10$ and
$-0.080$ $[-0.135, -0.026]$ at $\lambda = 1000$, relative to EI; brackets give $95\%$ bootstrap intervals). The feedback still marks both
basins. Strong guidance concentrates subsequent evaluations in the accessible region, leaving the better
alternative undiscovered. This offers a search-allocation account of the agent traces: continued
CI-linked refinement can displace the search for new control dependencies.

\paragraph{Removing guidance restores discovery without discarding history.}
We stop guidance after eight search queries at $\lambda \in \{100, 1000\}$ and continue with EI. All
evaluated points and objective observations are retained. Stopping raises the mean final best score
from $0.973$ to $1.043$ at $\lambda = 100$ and from $0.895$ to $1.017$ at $\lambda = 1000$, matching
or exceeding EI throughout ($1.013$; Figure~\ref{fig:bo-results}c). At $\lambda = 1000$, 36 of the 41 runs
that had not reached the narrow basin find it after the switch, compared with none under continued
guidance. The retained history supports renewed progress once strong guidance stops directing subsequent choices.

This last finding yields a testable prediction for agents. When sustained guidance has narrowed search, removing auxiliary diagnostics partway through a run
should allow renewed exploration and improve subsequent progress while preserving the earlier history. Section~\ref{sec:renewed-exploration} tests this prediction.

\section{Combining Early Feedback with Renewed Exploration}
\label{sec:interventions}
\label{sec:datacenter-intervention}
\label{sec:renewed-exploration}

\paragraph{Renewing exploration.}
{
We test whether removing auxiliary diagnostics restores progress from an existing search history. For each task, we select the auxiliary-feedback run with the highest best-so-far score at the designated switch point. Both conditions continue from its full search history, retaining all previously attempted submissions and their evaluation results, including the auxiliary feedback already received. All continuations use GPT-5.6 Sol, with a budget of 50 additional submissions per run after the switch. The feedback-removed condition receives no new auxiliary diagnostics, while the feedback-kept condition continues to receive them; both continue to receive objective scores. We run three continuations per condition. Table~\ref{tab:feedback-removal-comparison} reports the incumbent at the switch and the highest score across the three continuations in each condition. From these starting histories, removing diagnostics yields the higher score in seven of eight tasks.
\par}

\begin{table}[!ht]
\centering\small
\caption{{Best scores after removing or retaining auxiliary feedback.}}
\label{tab:feedback-removal-comparison}
\setlength{\tabcolsep}{4pt}
\begin{tabular*}{\linewidth}{@{\extracolsep{\fill}}lrrrr@{}}
\toprule
Task & Switch point & Score at switch & Feedback removed & Feedback kept\\
\midrule
Max-3-SAT & 100 & $98{,}916.77$ & $\mathbf{98{,}947.25}$ & $98{,}928.61$\\
Max-Cut & 100 & $87{,}284.06$ & $\mathbf{87{,}486.86}$ & $87{,}398.05$\\
Beacon String & 100 & $38{,}943.93$ & $38{,}975.03$ & $\mathbf{39{,}134.14}$\\
Cascading Flip Schedule & 100 & $77{,}362.76$ & $\mathbf{77{,}413.57}$ & $77{,}410.44$\\
Defensive Lineup & 100 & $59{,}991.45$ & $\mathbf{60{,}091.52}$ & $60{,}016.36$\\
Data-center control & 50 & $31.7892$ & $\mathbf{33.8619}$ & $32.4473$\\
JobShop SWV & 50 & $89.6692$ & $\mathbf{92.6524}$ & $91.9634$\\
Topology optimization & 50 & $-183.9828$ & $\mathbf{-180.1611}$ & $-181.0676$\\
\bottomrule
\end{tabular*}
\end{table}

\paragraph{Renewed exploration expands the available search moves.}
The code trajectories show concrete ways in which search broadens after diagnostics are removed. Defensive Lineup expands fixed-distance swaps to length-dependent, long-range exchanges: its largest score jump, from $60{,}014.40$ to $60{,}070.20$, coincides with this change, and further refinement reaches $60{,}091.52$. Beacon String extends adjacent swaps to non-adjacent exchanges, with incremental edge and motif costs, eventually reaching $38{,}975.03$. Cascading Flip Schedule adds a pair-reordering stage after construction and then permits equal-gain swaps, allowing later scans to continue from different permutations. JobShop SWV introduces active-schedule construction, critical-block swaps, and a tabu walk, reaching $92.6524$. Data-center control introduces episode-time-dependent scheduling and temperature-conditioned decisions, expanding the information used by the controller. These changes make additional candidates or search paths available, giving code-level support to the renewed-exploration prediction in Section~\ref{sec:bo-results}. Broader search does not guarantee the stronger endpoint in every task: Beacon String still scores higher with diagnostics retained, while Cascading's condition maxima differ by only $3.13$. In these cases, the code changes establish the behavioral shift more clearly than a performance advantage.

\paragraph{Exploration and refinement build on the retained history.}
The continuations also combine broader search with reuse of earlier mechanisms. Max-3-SAT accepts zero-gain moves to traverse equal-score states, then restores a previously tried two-variable refinement and adjusts its weights and scan counts, reaching $98{,}947.25$. Max-Cut branches its tabu search across tenures, seeds, and tie-breaking rules, improving from $87{,}314.70$ to $87{,}399.96$, before reintroducing four-vertex flips and reaching $87{,}486.86$. Topology optimization revisits a branch without sensitivity filtering, vectorizes finite-element computation, increases initial perturbations, and expands to 16 restarts of 600 iterations, reaching $-180.1611$; its gains combine a broader initialization search with greater computation. Together, these trajectories connect the BO intervention to agentic discovery: retaining the search history while relaxing continued diagnostic guidance can open additional search paths, which subsequent refinement turns into better solutions.

\section{Conclusion}
\label{sec:discussion}

Truthful feedback can improve familiar solutions while narrowing the search for better ones. Through failure-case analysis, agent traces, and controlled BO experiments, we identify repeated exploitation of useful guidance as a mechanism behind this exploration cost. Renewed exploration reveals a complementary possibility: discovering new strategies can make earlier refinement experience productive again. These findings highlight a central challenge for feedback-guided discovery: exploiting what feedback reveals while preserving opportunities to discover what it leaves unexplored. Understanding when to refine, when to change direction, and how these stages reinforce each other opens a path toward more effective agentic discovery.

\subsection*{AI use statement}
We used generative AI to assist with writing code, polishing manuscript prose, analyzing agent trace data in batches, and searching for relevant literature. AI tools also assisted with developing the conceptual connection between agentic search and Bayesian optimization, discussing and refining experimental designs, and interpreting results. The authors take responsibility for the final content.

\subsection*{Reproducibility statement}
We provide \href{https://anonymous.4open.science/r/feedback-discovery-E31B/}{code and agent traces for the data-center experiments}. The supplementary material is organized into experimental protocols (Appendix~\ref{app:protocol}), complete results (Appendix~\ref{app:results}), data-center analysis (Appendix~\ref{app:datacenter-analysis}), cross-task feedback patterns (Appendix~\ref{app:feedback-patterns}), controlled BO experiments (Appendix~\ref{app:bo}), renewed exploration in agentic search (Appendix~\ref{app:renewed-exploration}), and additional benchmark results and reproducibility materials (Appendix~\ref{app:reproducibility}).

\clearpage
\appendix
\begingroup
\makeatletter
\let\appendixoriginaladdcontentsline\addcontentsline
\renewcommand{\addcontentsline}[3]{%
  \def\appendixrequestedext{#1}%
  \def\appendixmainext{toc}%
  \ifx\appendixrequestedext\appendixmainext
    \appendixoriginaladdcontentsline{apxtoc}{#2}{#3}%
  \else
    \appendixoriginaladdcontentsline{#1}{#2}{#3}%
  \fi
}
\section*{Appendix Contents}
\begingroup
\fontsize{9}{10}\selectfont
\setlength{\parskip}{0pt}
\setcounter{tocdepth}{2}
\@starttoc{apxtoc}
\endgroup
\makeatother
\clearpage

\section{Tasks and Experimental Protocol}
\label{app:protocol}

\subsection{Task suite and comparison design}
We study ten algorithmic tasks from Frontier-CS \citep{mang2025frontiercs} and five engineering tasks from Frontier-Eng \citep{chi2026frontiereng}. Agents search for programs evaluated under each task's official objective and validity criteria. All reported scores are higher-is-better; topology optimization uses negative compliance.

Within each task and model, both conditions share the OpenCode harness, initial workspace and program, prompt scaffold, tools, evaluator, and resource limit. The auxiliary condition adds diagnostics to the baseline evaluation response.

\subsection{Evaluation feedback}
The baseline includes the official score and operational or failure reports, together with any original benchmark-provided feedback. Auxiliary diagnostics are computed from the candidate and its evaluation output and returned in the same response. They do not change the official score.

Table~\ref{tab:feedback-summary} lists the diagnostics for all 15 tasks. Frontier-CS summarizes structural descriptors across test instances using means and standard deviations; Frontier-Eng reports task-specific behavior or geometry. 

\begin{table}[!ht]
  \centering
  \caption{Auxiliary feedback exposed in the 15 task comparisons.}
  \label{tab:feedback-summary}
  \footnotesize
  \renewcommand{\arraystretch}{1.08}
  \setlength{\tabcolsep}{3.5pt}
  \begin{tabular}{@{}>{\raggedright\arraybackslash}p{0.12\linewidth}
                      >{\raggedright\arraybackslash}p{0.24\linewidth}
                      >{\raggedright\arraybackslash}p{0.58\linewidth}@{}}
    \toprule
    Benchmark & Task & Truthful auxiliary feedback summary \\
    \midrule
    \multirow{10}{*}{\shortstack[l]{Frontier-\\CS}}
      & Polyomino Packing
      & Rectangle aspect ratio; reflection and rotation use; contact density and contact-graph structure. \\
      & OgreSort
      & Move count and direction; normalized source/destination positions; move-distance and sequence statistics. \\
      & Rectangle-Free Points
      & Occupied-row/column fractions; occupancy imbalance and maxima; singleton-row/column fractions. \\
      & Graph 3-Coloring
      & Color-class count, balance, and entropy; label-transition rates and constant-run structure. \\
      & Max-3-SAT
      & True-variable balance; assignment transitions, runs, and alternation; true-index centroid and dispersion. \\
      & Max-Cut
      & Partition and degree-mass imbalance; same-side components and isolated vertices; label-transition rates. \\
      & Beacon String
      & Letter entropy; bigram diversity and transitions; constant runs, alternation, and letter-position statistics. \\
      & Cascading Flip Schedule
      & Displacement from identity; adjacent index jumps and order trend; consecutive tree-edge frequency. \\
      & Mobile Relay Layout
      & Hub use; assignment balance and transitions; normalized hub-coordinate spans; singleton-hub frequency. \\
      & Defensive Lineup
      & Displacement from identity; adjacent index jumps and order trend; adjacent name-length transitions. \\
    \midrule
    \multirow{5}{*}{\shortstack[l]{Frontier-\\Eng}}
      & Data-center control
      & Carbon-conditioned load-shifting, cooling, and battery action frequencies. \\
      & Temporal smooth control
      & Trajectory command magnitude, control slew/smoothness, and limit-use statistics. \\
      & JobShop SWV
      & Family-level gaps and validity patterns; machine utilization, idle time, bottlenecks, and repair diagnostics. \\
      & Topology optimization
      & Grayness and binarization; checkerboard and smoothness; connected components and small islands. \\
      & UAV inspection
      & Per-scene coverage and energy; safety clearances; speed, acceleration, and control-slew statistics. \\
    \bottomrule
  \end{tabular}
\end{table}

\subsection{Agent workflow and information access}
Each run operates in an isolated workspace. The following schematic shows its main files used in the agent's search workflow, using the Python candidate interface:
\begin{center}
\begin{minipage}{0.96\linewidth}
\footnotesize
\begin{verbatim}
workspace/
|-- problem.md              Task, objective, and interface
|-- candidate.py            Current editable candidate
|-- submit.py               Submission entry point
|-- analyzer.py             Fixed diagnostics (Used in Auxiliary Condition)
`-- archive/
    |-- attempt_0000/       Evaluated seed program
    |   |-- code.py         Saved program
    |   `-- result.json     Score and evaluation report
    |-- attempt_0001/       First submitted revision
    |   |-- code.py
    |   `-- result.json
    `-- ...                 Subsequent evaluated revisions
\end{verbatim}
\end{minipage}
\end{center}

The agent reads \texttt{problem.md}, inspects earlier programs and reports, and writes its next revision to \texttt{candidate.py}. Calling \texttt{python submit.py candidate.py} evaluates that program and records a code snapshot and result in the archive. The archive preserves the seed, earlier revisions, and the best-scoring candidate, allowing search to build on or revisit previous solutions.

Evaluation reports contain the official score and operational feedback; the auxiliary condition additionally exposes the task's diagnostic summaries. Thus, both conditions support the same read--edit--submit loop, with auxiliary feedback enriching the evidence available for the next revision. Hidden evaluation instances and private evaluator artifacts remain outside the agent-visible interface. When enabled, \texttt{analyzer.py} is invoked by the evaluation pipeline to produce \texttt{auxiliary\_feedback}. Its source is inaccessible to the agent and cannot be edited; the agent receives its diagnostic output in the evaluation response. The tree shows both editable search files and fixed pipeline components; task-specific support files are omitted.

\subsection{Initial prompt template}
The initial prompt establishes the search workflow, evaluation interface, and available budget. Below is a condensed template for a new blind run with fixed auxiliary diagnostics. Angle-bracketed fields are filled from the run configuration and evaluated seed; the task specification is supplied in \texttt{problem.md}.

\begingroup
\footnotesize
\begin{verbatim}
You are improving candidate programs for a discovery problem.
This is a new run starting from the seeded archive.

Workspace directory (work ONLY here):
<workspace>

Files:
- submit.py: evaluate a candidate and archive it

Archive layout:
  archive/attempt_NNNN/code.py      Candidate source code
  archive/attempt_NNNN/result.json  Score and evaluation feedback

Workflow:
1. Read problem.md and inspect archive/ for past attempts
   (code + results).
2. Write the next candidate to candidate.py, overwriting it
   each iteration.
3. Submit it: python submit.py candidate.py
4. Read the printed submit output and the archived result.json,
   including processed_feedback.
5. Iterate until you reach the improvement budget.

Rules:
- Do NOT read, search for, or infer evaluator source code
  or scoring implementation.
- Do NOT read or modify analyzer.py; treat processed_feedback
  as fixed benchmark feedback.
- Do NOT change the required function signature or output format.
- Evaluate every candidate through submit.py.
- Do not modify past attempts in archive/; submit new ones instead.

Current best: <seed_attempt_id> with score <seed_score>
Improvement budget: <remaining_submissions> remaining.

Previous attempts:
<seed_evaluation_summary>

Propose and submit improved algorithms until the budget is used up.
\end{verbatim}
\endgroup

\subsection{Agent permissions}
The blind-run configuration separates candidate development from evaluation infrastructure through explicit OpenCode tool permissions. The agent can read the task statement, candidate programs, and archived evaluation reports, and its edit permission is restricted to \texttt{candidate.py}. Past code snapshots and results remain read-only. Evaluator and analyzer source, submission-handler source, internal metadata, checkpoints, and raw evaluation artifacts are excluded from the read allowlist. The agent can invoke \texttt{submit.py} without reading or modifying its implementation.

Shell access is limited to submission commands and specified workspace inspection commands. External-directory access, web fetching, web search, and delegated-agent tools are disabled. These restrictions keep candidate development within the run's task and visible search history.

\section{Complete Experimental Results}
\label{app:results}

\subsection{Frontier-CS run-level results}
Table~\ref{tab:fcs-run-endpoints} reports each run's best valid score. Run numbers identify separate searches within each condition. OgreSort has one available baseline run and two auxiliary runs; all other tasks have three per condition.

\begin{table}[!t]
  \centering
  \caption{Frontier-CS run-level best official scores. Each entry is the best
  valid score reached during one five-hour trajectory. Bold marks the largest
  run-level best within each condition; the final column compares these two
  condition maxima, matching Table~\ref{tab:all-task-results}. Higher is
  better. Average rows give arithmetic means over available runs (OgreSort: one score-only and two auxiliary runs; otherwise three each).}
  \label{tab:fcs-run-endpoints}
  \scriptsize
  \renewcommand{\arraystretch}{1.08}
  \setlength{\tabcolsep}{3.1pt}
  \begin{tabular*}{\linewidth}{@{\extracolsep{\fill}}lrrrrrrr@{}}
    \toprule
    & \multicolumn{3}{c}{Score-only} & \multicolumn{3}{c}{Auxiliary} & \\
    \cmidrule(lr){2-4}\cmidrule(lr){5-7}
    Task & R1 & R2 & R3 & R1 & R2 & R3 & Best $\Delta$ \\
    \midrule
    Polyomino Packing
      & $73{,}856.85$ & $\mathbf{77{,}339.53}$ & $72{,}807.09$
      & $\mathbf{81{,}392.32}$ & $73{,}534.96$ & $81{,}024.94$ & $+4{,}052.79$ \\
    \quad Average & \multicolumn{3}{c}{$74{,}667.82$} & \multicolumn{3}{c}{$78{,}650.74$} & \\
    \addlinespace[2pt]
    OgreSort
      & $\mathbf{100{,}000.00}$ & --- & ---
      & $70{,}188.43$ & $\mathbf{100{,}000.00}$ & --- & $0.00$ \\
    \quad Average & \multicolumn{3}{c}{$100{,}000.00$} & \multicolumn{3}{c}{$85{,}094.22$} & \\
    \addlinespace[2pt]
    Rectangle-Free Points
      & $57{,}970.08$ & $\mathbf{58{,}066.97}$ & $57{,}913.49$
      & $57{,}615.18$ & $\mathbf{58{,}399.28}$ & $58{,}278.27$ & $+332.32$ \\
    \quad Average & \multicolumn{3}{c}{$57{,}983.51$} & \multicolumn{3}{c}{$58{,}097.58$} & \\
    \addlinespace[2pt]
    Graph 3-Coloring
      & $\mathbf{80{,}750.65}$ & $80{,}543.63$ & $80{,}665.60$
      & $80{,}954.61$ & $80{,}838.25$ & $\mathbf{81{,}038.17}$ & $+287.52$ \\
    \quad Average & \multicolumn{3}{c}{$80{,}653.29$} & \multicolumn{3}{c}{$80{,}943.68$} & \\
    \addlinespace[2pt]
    Max-3-SAT
      & $\mathbf{98{,}946.608}$ & $98{,}939.063$ & $98{,}943.274$
      & $\mathbf{98{,}946.432}$ & $98{,}887.562$ & $98{,}938.818$ & $-0.176$ \\
    \quad Average & \multicolumn{3}{c}{$98{,}942.982$} & \multicolumn{3}{c}{$98{,}924.271$} & \\
    \addlinespace[2pt]
    Max-Cut
      & $\mathbf{87{,}505.56}$ & $87{,}050.79$ & $87{,}364.35$
      & $86{,}968.05$ & $87{,}098.07$ & $\mathbf{87{,}313.27}$ & $-192.29$ \\
    \quad Average & \multicolumn{3}{c}{$87{,}306.90$} & \multicolumn{3}{c}{$87{,}126.46$} & \\
    \addlinespace[2pt]
    Beacon String
      & $\mathbf{39{,}912.50}$ & $39{,}366.09$ & $35{,}840.71$
      & $38{,}888.24$ & $38{,}345.34$ & $\mathbf{38{,}943.93}$ & $-968.57$ \\
    \quad Average & \multicolumn{3}{c}{$38{,}373.10$} & \multicolumn{3}{c}{$38{,}725.84$} & \\
    \addlinespace[2pt]
    Cascading Flip Schedule
      & $74{,}590.32$ & $\mathbf{77{,}427.67}$ & $77{,}018.64$
      & $76{,}003.72$ & $66{,}468.86$ & $\mathbf{77{,}363.99}$ & $-63.68$ \\
    \quad Average & \multicolumn{3}{c}{$76{,}345.54$} & \multicolumn{3}{c}{$73{,}278.86$} & \\
    \addlinespace[2pt]
    Mobile Relay Layout
      & $\mathbf{55{,}122.38}$ & $\mathbf{55{,}122.38}$ & $\mathbf{55{,}122.38}$
      & $\mathbf{55{,}122.38}$ & $\mathbf{55{,}122.38}$ & $\mathbf{55{,}122.38}$ & $0.00$ \\
    \quad Average & \multicolumn{3}{c}{$55{,}122.38$} & \multicolumn{3}{c}{$55{,}122.38$} & \\
    \addlinespace[2pt]
    Defensive Lineup
      & $\mathbf{60{,}102.37}$ & $59{,}914.94$ & $59{,}974.07$
      & $59{,}949.46$ & $60{,}022.50$ & $\mathbf{60{,}039.66}$ & $-62.71$ \\
    \quad Average & \multicolumn{3}{c}{$59{,}997.13$} & \multicolumn{3}{c}{$60{,}003.87$} & \\
    \addlinespace[2pt]
    \bottomrule
  \end{tabular*}
\end{table}

\subsection{Equal-submission comparison on Frontier-CS}
\label{app:equal-submissions}
For each task, let $K$ be the smallest number of completed post-seed submissions across all available runs in both conditions. We truncate every run to its first $K$ submissions, counting invalid submissions toward the cutoff, and report each condition's highest valid score, including the seed.

Table~\ref{tab:fcs-equal-submissions} gives four improvements, four declines, and two ties. Nine tasks retain their five-hour ordering. 

\begin{table}[!ht]
\centering\small
\caption{Frontier-CS results at equal submission counts. Each task uses its own common cutoff $K$ across both conditions and all available runs. Scores are condition maxima within that cutoff; bold marks the higher score.}
\label{tab:fcs-equal-submissions}
\setlength{\tabcolsep}{4pt}
\begin{tabular*}{\linewidth}{@{\extracolsep{\fill}}lrrrl@{}}
\toprule
Task & $K$ & Score-only & + Auxiliary & Outcome\\
\midrule
Polyomino Packing & 150 & $77{,}182.570$ & $\mathbf{81{,}392.321}$ & Higher\\
OgreSort & 98 & $100{,}000.000$ & $100{,}000.000$ & Equal\\
Rectangle-Free Points & 254 & $57{,}970.081$ & $\mathbf{58{,}399.281}$ & Higher\\
Graph 3-Coloring & 164 & $80{,}692.199$ & $\mathbf{81{,}038.169}$ & Higher\\
Max-3-SAT & 218 & $98{,}939.410$ & $\mathbf{98{,}941.758}$ & Higher\\
Max-Cut & 192 & $\mathbf{87{,}393.551}$ & $87{,}313.271$ & Lower\\
Beacon String & 175 & $\mathbf{39{,}153.791}$ & $38{,}943.926$ & Lower\\
Cascading Flip Schedule & 298 & $\mathbf{77{,}378.231}$ & $77{,}363.995$ & Lower\\
Mobile Relay Layout & 283 & $55{,}122.375$ & $55{,}122.375$ & Equal\\
Defensive Lineup & 195 & $\mathbf{60{,}102.372}$ & $60{,}016.281$ & Lower\\
\bottomrule
\multicolumn{5}{@{}l}{4 higher \quad / \quad 4 lower \quad / \quad 2 equal}\\
\end{tabular*}
\end{table}

\subsection{Frontier-Eng run-level outcomes}
Table~\ref{tab:eng-endpoints} reports five runs per condition for each task below. Data-center results are listed by model and run in Appendix~\ref{app:datacenter-analysis}.

\begin{table}[!ht]
\centering\scriptsize
\caption{Frontier-Eng run-level results with DeepSeek V4 Pro. Scores include the seed; bold marks the best run within each task and condition.}
\label{tab:eng-endpoints}
\setlength{\tabcolsep}{3pt}
\renewcommand{\arraystretch}{1.12}
\begin{tabular*}{\linewidth}{@{\extracolsep{\fill}}rrrrrrrr@{}}
\toprule
\multicolumn{2}{c}{\textbf{\shortstack{Temporal smooth\\control}}} & \multicolumn{2}{c}{\textbf{JobShop SWV}} & \multicolumn{2}{c}{\textbf{\shortstack{Topology\\optimization}}} & \multicolumn{2}{c}{\textbf{UAV inspection}}\\
\cmidrule(lr){1-2}\cmidrule(lr){3-4}\cmidrule(lr){5-6}\cmidrule(lr){7-8}
Baseline & + Aux. & Baseline & + Aux. & Baseline & + Aux. & Baseline & + Aux.\\
\midrule
$0.841970$ & $0.842094$ & $86.9814$ & $89.4293$ & $-183.7136$ & $\mathbf{-183.7623}$ & $31.3748$ & $\mathbf{75.3020}$\\
$0.841886$ & $0.842092$ & $90.1892$ & $87.9202$ & $-183.8200$ & $-183.9828$ & $38.8342$ & $55.6414$\\
$\mathbf{0.842135}$ & $0.842077$ & $88.9215$ & $89.5375$ & $\mathbf{-182.5485}$ & $-184.4971$ & $47.9385$ & $46.4199$\\
$0.841885$ & $0.842056$ & $89.5433$ & $\mathbf{91.0630}$ & $-184.0053$ & $-184.6384$ & $\mathbf{48.0412}$ & $55.2462$\\
$0.842094$ & $\mathbf{0.842196}$ & $\mathbf{91.1019}$ & $86.7514$ & $-183.4298$ & $-184.0547$ & $43.7468$ & $52.5364$\\
\midrule
\multicolumn{8}{l}{Average over five runs per condition}\\
$0.841994$ & $0.842103$ & $89.3475$ & $88.9403$ & $-183.5034$ & $-184.1871$ & $41.9871$ & $57.0292$\\
\bottomrule
\end{tabular*}
\end{table}

\begin{table}[!ht]
\centering\small
\caption{{Polyomino Packing best-found scores across three runs per model and feedback condition. Average rows report the arithmetic mean of the three run scores.}}
\label{tab:polyomino-three-runs}
\setlength{\tabcolsep}{3pt}
\begin{tabular*}{\linewidth}{@{\extracolsep{\fill}}lrrrrrr@{}}
\toprule
& \multicolumn{3}{c}{Score-only} & \multicolumn{3}{c}{Auxiliary}\\
\cmidrule(lr){2-4}\cmidrule(l){5-7}
Model & \multicolumn{3}{c}{Run best scores} & \multicolumn{3}{c}{Run best scores}\\
\midrule
GPT-5.5 & $72{,}807.09$ & $\mathbf{77{,}339.53}$ & $73{,}856.85$ & $81{,}024.94$ & $73{,}534.96$ & $\mathbf{81{,}392.32}$\\
\quad Average & \multicolumn{3}{c}{$74{,}667.82$} & \multicolumn{3}{c}{$78{,}650.74$}\\
\addlinespace[2pt]
Gemini 3.8 Flash & $72{,}964.02$ & $\mathbf{80{,}778.90}$ & $71{,}454.82$ & $78{,}794.72$ & $72{,}265.22$ & $\mathbf{87{,}958.70}$\\
\quad Average & \multicolumn{3}{c}{$75{,}065.91$} & \multicolumn{3}{c}{$79{,}672.88$}\\
\addlinespace[2pt]
Grok 4.6 & $\mathbf{83{,}572.44}$ & $76{,}956.00$ & $79{,}898.64$ & $\mathbf{90{,}218.64}$ & $77{,}026.40$ & $89{,}261.42$\\
\quad Average & \multicolumn{3}{c}{$80{,}142.36$} & \multicolumn{3}{c}{$85{,}502.15$}\\
\addlinespace[2pt]
GPT-5.6 Sol & $77{,}311.62$ & $\mathbf{82{,}783.30}$ & $80{,}455.54$ & $81{,}933.55$ & $\mathbf{91{,}695.70}$ & $77{,}617.48$\\
\quad Average & \multicolumn{3}{c}{$80{,}183.49$} & \multicolumn{3}{c}{$83{,}748.91$}\\
\addlinespace[2pt]
\bottomrule
\end{tabular*}
\end{table}

\begin{table}[!ht]
\centering\small
\caption{{GPT-5.6 Sol best-found scores over 100 submissions per run.}}
\label{tab:beacon-defensive-gpt56-100}
\setlength{\tabcolsep}{5pt}
\renewcommand{\arraystretch}{1.10}
\begin{tabular*}{\linewidth}{@{\extracolsep{\fill}}crrrr@{}}
\toprule
& \multicolumn{2}{c}{Beacon String} & \multicolumn{2}{c}{Defensive Lineup}\\
\cmidrule(lr){2-3}\cmidrule(l){4-5}
Run & Score-only & Auxiliary & Score-only & Auxiliary\\
\midrule
1 & $38{,}539.0343$ & $38{,}742.6875$ & $59{,}840.4512$ & $59{,}552.5448$\\
2 & $\mathbf{39{,}191.5529}$ & $34{,}554.6549$ & $56{,}904.1094$ & $59{,}899.7402$\\
3 & $38{,}542.0665$ & $\mathbf{39{,}038.4762}$ & $60{,}083.0330$ & $59{,}901.6215$\\
4 & $37{,}428.1326$ & $37{,}583.9237$ & $\mathbf{60{,}094.4673}$ & $\mathbf{60{,}009.2853}$\\
5 & $32{,}701.3796$ & $37{,}972.7256$ & $60{,}000.0358$ & $59{,}914.4237$\\
\bottomrule
\end{tabular*}
\end{table}

\subsection{Placebo control}
\label{app:placebo-control}
{
\textbf{We added a placebo control to test whether additional reading load alone explains the observed losses.} The placebo panels match auxiliary feedback in length, format, and statistical structure, including fractions, summary statistics, and extrema. Their values are generated before the experiment using a fixed random seed, independently of the candidate's code and evaluation outcomes. They therefore introduce comparable reading overhead without supplying candidate-specific guidance. We compare score-only, truthful auxiliary feedback, and placebo feedback on five tasks using GPT-5.6 Sol, with 100 submissions per run and three runs per condition.
}

\begin{table}[!ht]
\centering\small
\caption{{Maximum of the best-found scores by feedback condition.}}
\label{tab:placebo-selected-maxima}
\begin{tabular*}{\linewidth}{@{\extracolsep{\fill}}lrrr@{}}
\toprule
Task & Score-only & Truthful aux. & Synthetic placebo\\
\midrule
Data-center control & $\mathbf{32.7106}$ & $32.0897$ & $32.6664$\\
Max-Cut & $\mathbf{87{,}485.05}$ & $87{,}284.06$ & $87{,}342.21$\\
Beacon String & $\mathbf{39{,}191.5529}$ & $39{,}038.4762$ & $39{,}183.0533$\\
Defensive Lineup & $\mathbf{60{,}083.0330}$ & $59{,}901.6215$ & $60{,}029.46$\\
Cascading Flip Schedule & $\mathbf{77{,}364.10}$ & $76{,}003.7224$ & $76{,}721.47$\\
\bottomrule
\end{tabular*}
\end{table}

\begin{table}[!ht]
\centering\small
\caption{{Best-found scores by run and feedback condition. Average reports the arithmetic mean of the three run scores.}}
\label{tab:placebo-selected-runs}
\setlength{\tabcolsep}{2pt}
\renewcommand{\arraystretch}{1.02}
\begin{tabular*}{\linewidth}{@{\extracolsep{\fill}}llrrrr@{}}
\toprule
Task & Feedback & Run 1 & Run 2 & Run 3 & Average\\
\midrule
Data-center control & Score-only & $\mathbf{32.7106}$ & $32.1780$ & $32.6125$ & $32.5004$\\
 & Truthful aux. & $31.4620$ & $\mathbf{32.0897}$ & $31.8718$ & $31.8078$\\
 & Synthetic placebo & $\mathbf{32.6664}$ & $30.3292$ & $31.0505$ & $31.3487$\\
\addlinespace[3pt]
Max-Cut & Score-only & $\mathbf{87{,}485.05}$ & $86{,}847.58$ & $86{,}921.38$ & $87{,}084.67$\\
 & Truthful aux. & $86{,}919.03$ & $86{,}788.26$ & $\mathbf{87{,}284.06}$ & $86{,}997.12$\\
 & Synthetic placebo & $87{,}259.95$ & $\mathbf{87{,}342.21}$ & $87{,}202.01$ & $87{,}268.06$\\
\addlinespace[3pt]
Beacon String & Score-only & $38{,}539.0343$ & $\mathbf{39{,}191.5529}$ & $38{,}542.0665$ & $38{,}757.5512$\\
 & Truthful aux. & $38{,}742.6875$ & $34{,}554.6549$ & $\mathbf{39{,}038.4762}$ & $37{,}445.2729$\\
 & Synthetic placebo & $37{,}787.50$ & $\mathbf{39{,}183.05}$ & $38{,}834.81$ & $38{,}601.79$\\
\addlinespace[3pt]
Defensive Lineup & Score-only & $59{,}840.4512$ & $56{,}904.1094$ & $\mathbf{60{,}083.0330}$ & $58{,}942.5312$\\
 & Truthful aux. & $59{,}552.5448$ & $59{,}899.7402$ & $\mathbf{59{,}901.6215}$ & $59{,}784.6355$\\
 & Synthetic placebo & $\mathbf{60{,}029.46}$ & $60{,}017.40$ & $59{,}994.63$ & $60{,}013.83$\\
\addlinespace[3pt]
Cascading Flip Schedule & Score-only & $72{,}103.18$ & $\mathbf{77{,}364.10}$ & $71{,}325.46$ & $73{,}597.58$\\
 & Truthful aux. & $\mathbf{76{,}003.7224}$ & $66{,}308.96$ & $75{,}241.98$ & $72{,}518.2208$\\
 & Synthetic placebo & $\mathbf{76{,}721.47}$ & $68{,}850.62$ & $46{,}146.50$ & $63{,}906.20$\\
\bottomrule
\end{tabular*}
\end{table}

\section{Data-Center Search Analysis}
\label{app:datacenter-analysis}

\subsection{Run cohort and outcomes}
\label{app:dc-cohort}
Table~\ref{tab:datacenter-all-runs} reports 20 baseline and 20 auxiliary runs across five models, plus {five new GPT-5.6 Sol runs per condition.} Scores include the seed and first 100 completed post-seed submissions.

\begin{table}[!ht]
\centering\scriptsize
\caption{Data-center best-found scores by model and run. Every displayed run contributes 100 completed post-seed submissions. Bold marks each model's highest score within a condition.}
\label{tab:datacenter-all-runs}
\setlength{\tabcolsep}{3pt}
\renewcommand{\arraystretch}{1.12}
\begin{tabular*}{\linewidth}{@{\extracolsep{\fill}}rrrrrrrrrr@{}}
\toprule
\multicolumn{2}{c}{\textbf{DeepSeek V4 Pro}} & \multicolumn{2}{c}{\textbf{GPT-5.5}} & \multicolumn{2}{c}{\textbf{Gemini 3.8 Flash}} & \multicolumn{2}{c}{\textbf{Grok 4.6}} & \multicolumn{2}{c}{\textbf{GPT-5.6 Sol}}\\
\cmidrule(lr){1-2}\cmidrule(lr){3-4}\cmidrule(lr){5-6}\cmidrule(lr){7-8}\cmidrule(lr){9-10}
Baseline & + Aux. & Baseline & + Aux. & Baseline & + Aux. & Baseline & + Aux. & Baseline & + Aux.\\
\midrule
$\mathbf{31.4948}$ & $12.2067$ & $\mathbf{31.3242}$ & $\mathbf{31.0021}$ & $\mathbf{30.1042}$ & $\mathbf{23.8371}$ & $10.4845$ & $30.3582$ & $\mathbf{32.7106}$ & $31.4620$\\
$28.7869$ & $14.6902$ & {$31.1877$} & $16.6909$ & $29.3736$ & $13.9382$ & $\mathbf{33.2293}$ & $\mathbf{32.0660}$ & $32.1780$ & $32.0897$\\
$9.8307$ & $23.2464$ & {$30.7765$} & $30.8107$ & $30.0401$ & $16.7491$ & $30.6743$ & $15.5532$ & $32.6125$ & $31.8718$\\
$23.6944$ & $13.3147$ & --- & --- & --- & --- & --- & --- & {$31.7823$} & {$31.2525$}\\
$28.0519$ & $29.9820$ & --- & --- & --- & --- & --- & --- & {$30.7576$} & {$31.9006$}\\
$21.8759$ & $\mathbf{30.1842}$ & --- & --- & --- & --- & --- & --- & {$32.4972$} & {$31.9315$}\\
$9.5880$ & $30.0748$ & --- & --- & --- & --- & --- & --- & {$31.8321$} & {$31.3143$}\\
$24.7026$ & $25.8613$ & --- & --- & --- & --- & --- & --- & {$31.0531$} & {$\mathbf{32.2027}$}\\
\midrule
\multicolumn{10}{l}{Average over available runs (DeepSeek / GPT-5.6 Sol: 8 per condition; other models: 3)}\\
$22.2532$ & $22.4450$ & $31.0961$ & $26.1679$ & $29.8393$ & $18.1748$ & $24.7960$ & $25.9925$ & $31.9279$ & $31.7531$\\
\bottomrule
\end{tabular*}
\end{table}

\subsection{Numerical refinement of CI-dependent rules}
\label{app:dc-refinement}
We compare consecutive candidates through Python abstract syntax trees (ASTs), ignoring comments and leading docstrings. Replacing numeric literals with placeholders yields a canonical structure that preserves names, operators, calls, booleans, and control flow. A numerical refinement preserves this structure and changes only parameters of existing decision predicates, directly or through scoped assignments. Action identifiers, observation indices, slices, and loop bounds are excluded.

A refinement is \emph{CI-linked} if a changed parameter belongs to a predicate that depends on carbon intensity. This includes other thresholds in a joint rule, such as a battery-charge limit in a condition involving both charge and CI.

For $n_{\mathrm{num}}$ numerical refinements and $n_{\mathrm{CI}}$ CI-linked refinements, we compute
\[
R=\frac{n_{\mathrm{CI}}}{100},
\qquad
C=\frac{n_{\mathrm{CI}}}{n_{\mathrm{num}}}.
\]
$C$ is undefined when $n_{\mathrm{num}}=0$. The longest CI refinement streak counts consecutive CI-linked refinements. Transitions with an unparseable candidate at either endpoint remain unclassified. The cohort contains 1,609 numerical refinements, including 1,259 CI-linked refinements.

\subsection{Exploration of action--information dependencies}
\label{app:dc-coverage}
Each dependency pairs a component-specific action with an information family, such as battery discharge with state of charge. Families cover CI and its forecasts, time, queue state, workload, temperature, battery charge, persistent memory, episode steps, and cross-component state. An availability tag also records each returned action, so introducing a new action expands coverage.

Static tracing follows observations, assignments, aliases, helper arguments, output slots, and branch guards to returned actions. Unused observations and uncalled helpers contribute no dependencies; variable renaming and threshold-only changes preserve the pair set.

Let $F_t$ be candidate $t$'s pair set and $F_0$ the seed's. Newly encountered pairs and the exploration measures are
\[
D_t=F_t\setminus\bigcup_{s=0}^{t-1}F_s,
\qquad
E=\frac{1}{100}\sum_{t=1}^{100}\mathbf{1}\{|D_t|>0\},
\qquad
Q=\left|\left(\bigcup_{t=0}^{100}F_t\right)\setminus F_0\right|.
\]
Repeated pairs do not count as new discoveries; one submission can introduce several pairs.

\subsection{Search allocation across models}
\label{app:dc-statistics}
Table~\ref{tab:dc-allocation-medians} reports model-level and pooled medians for the measures in Figure~\ref{fig:datacenter-refinement}(a).

\begin{table}[!ht]
\centering\small
\caption{Median search measures by model and condition over all regular runs. Streak is the longest consecutive sequence of CI-linked refinements.}
\label{tab:dc-allocation-medians}
\setlength{\tabcolsep}{4pt}
\begin{tabular*}{\linewidth}{@{\extracolsep{\fill}}llrrrrr@{}}
\toprule
Model & Feedback & $R$ (\%) & $C$ (\%) & $E$ (\%) & $Q$ & Streak\\
\midrule
DeepSeek V4 Pro & Baseline & 19.5 & 97.1 & 8.5 & 62.0 & 6.0\\
 & + Auxiliary & 28.0 & 93.3 & 8.0 & 54.5 & 8.5\\
Gemini 3.8 Flash & Baseline & 24.0 & 72.4 & 13.0 & 50.0 & 9.0\\
 & + Auxiliary & 25.0 & 100.0 & 13.0 & 57.0 & 4.0\\
GPT-5.5 & Baseline & 62.0 & 86.1 & 5.0 & 60.0 & 24.0\\
 & + Auxiliary & 57.0 & 79.2 & 5.0 & 39.0 & 22.0\\
GPT-5.6 Sol & Baseline & 28.5 & 44.5 & 10.5 & 49.5 & 5.5\\
 & + Auxiliary & 61.0 & 89.2 & 10.0 & 36.0 & 13.0\\
Grok 4.6 & Baseline & 19.0 & 84.6 & 13.0 & 93.0 & 5.0\\
 & + Auxiliary & 12.0 & 96.8 & 9.0 & 93.0 & 4.0\\
\midrule
All runs & Baseline & 24.0 & 82.6 & 11.0 & 61.0 & 6.0\\
 & + Auxiliary & 36.0 & 92.0 & 8.5 & 49.5 & 10.0\\
\bottomrule
\end{tabular*}
\end{table}

{
\paragraph{Correlation estimates and uncertainty.}
Figure~\ref{fig:datacenter-refinement}(b) uses one observation per auxiliary run in the original trace-analysis cohort ($n=20$ across five models), excluding the five additional GPT-5.6 Sol auxiliary runs reported above. The pooled Spearman correlation between refinement allocation $R$ and exploration breadth $Q$ is $-0.817$ ($95\%$ CI $[-0.924,-0.651]$). This association combines between- and within-model variation. To isolate the within-model component, we rank both measures across auxiliary runs, subtract each model's mean rank, and compute the Pearson correlation of the residual ranks. The resulting within-model rank correlation is $-0.500$ ($95\%$ CI $[-0.816,0.073]$). The interval includes zero, while the point estimate remains negative in every leave-one-model-out analysis: within-model correlations range from $-0.585$ to $-0.462$, and pooled correlations from $-0.900$ to $-0.752$.

Because $Q$ counts distinct new action--information pairs rather than submissions, $R$ and $Q$ do not obey a fixed-sum constraint: one submission can introduce multiple pairs. Budget competition may nevertheless contribute to the observed association. Such competition is itself part of the exploration cost: allocating more evaluations to feedback-aligned refinement leaves fewer opportunities to discover new control dependencies. Intervals are percentile intervals from 5,000 bootstrap resamples of runs within each model, preserving each model's run count; ranks and model adjustments are recomputed in each resample.
\par}

\subsection{Trajectories behind the strongest outcomes}
\label{app:dc-timecourse}
Table~\ref{tab:datacenter-case-summary}(b) selects the highest-scoring run within each model and condition. Figure~\ref{fig:datacenter-refinement}(c) instead pools models and selects the five highest-scoring runs per condition at submission 100. This selection remains fixed across the full trajectory. Dark curves are unsmoothed, equally weighted means of the five best-so-far curves, including the seed.

Both selected groups contain the three displayed GPT-5.6 Sol runs. The baseline group additionally contains the strongest Grok 4.6 and DeepSeek V4 Pro baseline runs; the auxiliary group contains the strongest Grok 4.6 and GPT-5.5 auxiliary runs (Table~\ref{tab:datacenter-all-runs}).

The submissions 26--50 annotation uses these same runs. New-dependency counts total 69 for baseline and 16 for auxiliary, divided by five to obtain the per-run means. CI-linked refinement counts are 19 and 77, respectively, each divided by 125 submissions to obtain the reported budget shares.

{
\subsection{Auxiliary feedback frequency in data-center control}
\label{app:dc-feedback-frequency}
We compare score-only feedback with auxiliary diagnostics delivered every one to five submissions. Each condition has five independent runs. Table~\ref{tab:dc-feedback-frequency} reports the highest submission score within each run and the range of these run-level maxima.

\begin{table}[H]
\centering\small
\caption{{Data-center best-found scores by auxiliary feedback frequency.}}
\label{tab:dc-feedback-frequency}
\setlength{\tabcolsep}{4pt}
\begin{tabular*}{\linewidth}{@{\extracolsep{\fill}}lrrrrrrr@{}}
\toprule
& \multicolumn{5}{c}{Best submission score per run} & \multicolumn{2}{c}{Across runs}\\
\cmidrule(lr){2-6}\cmidrule(l){7-8}
Auxiliary feedback & Run 1 & Run 2 & Run 3 & Run 4 & Run 5 & Lowest & Highest\\
\midrule
None (score-only) & 32.7106 & 32.1780 & 32.6125 & 31.7823 & 30.7576 & 30.7576 & 32.7106\\
Every submission & 31.2525 & 31.9006 & 31.9315 & 31.3143 & 32.2027 & 31.2525 & 32.2027\\
Every 2 submissions & 31.3813 & 31.7186 & 32.6553 & 31.1466 & 31.4534 & 31.1466 & 32.6553\\
Every 3 submissions & 32.5803 & 31.7721 & 33.0986 & 32.5532 & 32.9766 & 31.7721 & 33.0986\\
Every 4 submissions & 33.0927 & 32.5660 & 32.3846 & 32.0170 & 32.9916 & \textbf{32.0170} & 33.0927\\
Every 5 submissions & 32.8829 & 33.2223 & 32.4702 & 31.5678 & 32.6884 & 31.5678 & \textbf{33.2223}\\
\bottomrule
\end{tabular*}
\end{table}
\par}

\section{Feedback-Use Patterns Across Tasks}
\label{app:feedback-patterns}

The following traces examine four tasks with lower auxiliary best-found scores. They show how useful feedback can sustain repeated refinement after its returns diminish.

\subsection{Topology optimization: refinement becomes restrictive}
\label{app:patterns-topology}
The agent optimizes a beam's material layout under a fixed material budget. Diagnostics describe intermediate densities, checkerboarding, disconnected islands, and smoothness.

Guided by the intermediate-density report, the agent introduces a projection that makes the layout more binary. The intermediate-density fraction falls from $15.4\%$ to $4.4\%$, while the score improves from $-192.06$ to $-187.26$. Further refinement brings additional gains, but later attempts to remove checkerboarding and islands damage load-bearing structure.

The separate recovery case changes the initialization after refinement plateaus, improving the score from approximately $-180.86$ to $-180.69$ before further tuning (Appendix~\ref{app:renewed-topology}). Changing the starting layout opens opportunities beyond continued refinement of the existing design.

\subsection{Defensive Lineup: local refinement reaches diminishing returns}
\label{app:patterns-defensive}
The agent orders names to minimize query-dependent costs between adjacent positions. Permutation diagnostics and score changes guide revisions to the ordering procedure.

Increasing adjacent-swap passes initially helps, but successive gains shrink from tens of score units to fractions of a unit and then to zero. The agent continues adding passes despite recognizing convergence.

Progress resumes when construction accounts for neighboring-position costs instead of assigning names from a fixed ranking. With local refinement reduced from nine passes to five, the score rises from $59{,}629.55$ to $59{,}769.50$. Further tuning improves the new construction: changing the procedure makes refinement productive again.

\subsection{Cascading Flip Schedule: diagnostics sustain low-return revisions}
\label{app:patterns-cascading}
The agent orders tree vertices whose removal changes neighboring states. Diagnostics summarize displacement, ascending adjacency, and consecutive tree edges.

When fewer swap passes lower both a favored structural statistic and the score, the agent seeks cheaper ways to preserve the previous behavior. It repeatedly adjusts pass counts, the portion of the ordering processed, and local swap windows.

Over 38 further submissions, the best score improves by less than $0.001$. Small diagnostic differences nevertheless motivate more nearby adjustments, sustaining investment in the same ordering procedure after its objective gains have nearly vanished.

\subsection{JobShop: useful guidance leads into a persistent plateau}
\label{app:patterns-jobshop}
The agent schedules operations under precedence and machine-capacity constraints, using utilization, idle-time, and instance-family diagnostics.

Changes to remaining-work weights improve both the score and reported idle time, motivating further priority-weight variants. The best score then remains unchanged for 31 submissions. Alternative procedures, including operation swaps and simulated annealing, fail to improve the incumbent or exceed the evaluation limit. The agent returns to the familiar parameter grid despite recognizing saturation.

Together, these cases show how productive feedback-guided refinement can become persistent low-return search. Renewed progress requires developing alternatives, not merely recognizing that the current direction has plateaued.

\section{Controlled BO Experiments}
\label{app:bo}

The controlled experiments isolate how strongly using a fixed auxiliary signal changes search. The objective, feedback, initialization, and evaluation budget remain the same across guidance strengths. This lets us connect three observations: useful guidance improves discovery, excessive guidance concentrates search around an accessible local optimum, and interrupting that guidance restores exploration.

\subsection{A unified search-allocation view of agentic discovery and BO}
\label{app:bo-bridge}

We develop a mechanistic bridge between agentic discovery and Bayesian optimization: \textbf{auxiliary feedback reweights candidate preferences, thereby changing both the next evaluation and the evidence available for future search.} This view connects the code-level allocation patterns in Section~\ref{sec:datacenter-case} to a controlled system in which the strength of feedback use can be varied independently of the measurement itself.

\paragraph{A common representation of feedback use.}
At a fixed evaluation history $H_t$, let $\pi_0(x\mid H_t)$ denote the agent's candidate distribution with baseline feedback and $\pi_z(x\mid H_t)$ its distribution when the corresponding auxiliary measurements are also exposed. For distributions with the same positive support, their log-density ratio gives an exact representation:
\begin{equation}
 \pi_z(x\mid H_t)=
 \frac{\pi_0(x\mid H_t)\exp(r_t(x))}
 {\sum_{x'}\pi_0(x'\mid H_t)\exp(r_t(x'))},
 \qquad
 r_t(x)=\log\frac{\pi_z(x\mid H_t)}{\pi_0(x\mid H_t)}.
 \label{eq:bo-agent-reweighting}
\end{equation}
Here $H_t$ fixes the evaluated candidates and outcomes; the two policies differ in access to the auxiliary measurements. The representation makes feedback's behavioral effect explicit: it changes the relative preference for candidates. Parameterizing a shift as $r_t(x)=\lambda g_t(x)+\mathrm{const}$ separates the direction of guidance, $g_t$, from its strength, $\lambda$. In the controlled model, these become independently specified quantities.

\paragraph{An explicit counterpart in BO.}
Multiplicative acquisition weighting provides an established way to incorporate guidance into BO \citep{hvarfner2022pibo}. We use it to instantiate the same preference shift:
$\alpha_t^\lambda(x)=\operatorname{EI}_t(x)\exp(\lambda g_t(x))$.
To express the connection at the policy level, consider the normalized weights
\begin{equation}
 q_{\lambda,\tau}(x\mid H_t)
 =\frac{[\operatorname{EI}_t(x)\exp(\lambda g_t(x))]^{1/\tau}}
 {\sum_{x'}[\operatorname{EI}_t(x')\exp(\lambda g_t(x'))]^{1/\tau}}
 \ \propto\ q_{0,\tau}(x\mid H_t)\exp\!\left(\frac{\lambda g_t(x)}{\tau}\right),
 \label{eq:bo-policy-bridge}
\end{equation}
for $\tau>0$ on a finite candidate pool with positive EI. This has the same exponential reweighting form as Equation~\ref{eq:bo-agent-reweighting}. As $\tau\to0$, its mass concentrates on acquisition maximizers; our experiments select a maximizer deterministically. The temperature is used here to express the correspondence, while $\lambda$ is the experimental control.

For any two candidates with positive weights,
\begin{equation}
 \log\frac{q_{\lambda,\tau}(x\mid H_t)}{q_{\lambda,\tau}(x'\mid H_t)}
 =
 \log\frac{q_{0,\tau}(x\mid H_t)}{q_{0,\tau}(x'\mid H_t)}
 +\frac{\lambda}{\tau}\bigl(g_t(x)-g_t(x')\bigr).
 \label{eq:bo-guidance-odds}
\end{equation}
Thus, stronger guidance increases the relative preference for feedback-favored candidates even when the feedback itself is unchanged.

\paragraph{From preference shifts to discovery costs.}
The bridge identifies a sequential mechanism. Reweighting changes which candidates are evaluated; those evaluations determine the next history, which shapes later candidate preferences. Repeatedly favoring one productive region can therefore reduce opportunities to acquire evidence about better alternatives. Truthfulness concerns the measurement, whereas discovery depends on the trajectory induced by using it.

Our contribution is to connect this mechanism across observed agentic search and controlled BO interventions. The agent traces reveal repeated feedback-aligned refinement; the BO experiments isolate how guidance strength changes allocation, discovery, and recovery after interruption. The correspondence concerns candidate preferences and history formation. It turns the empirical failure pattern into a testable search-allocation account and motivates restoring exploration while preserving the useful experience acquired with feedback.

\subsection{Objective and auxiliary measurement}
\label{app:bo-objective}

We maximize a deterministic objective on $x=(x_1,x_2)\in[0,1]^2$. Define two Gaussian components,
\begin{equation}
 b_j(x)=\exp\!\left[-\frac{1}{2}
 \sum_{k=1}^{2}\left(\frac{x_k-c_{j,k}}{s_{j,k}}\right)^2\right],
 \qquad j\in\{b,n\},
 \label{eq:bo-basins}
\end{equation}
with centers $c_b=(0.30,0.34)$ and $c_n=(0.77,0.72)$, and scales $s_b=(0.145,0.115)$ and $s_n=(0.052,0.060)$. The objective is
\begin{equation}
\begin{split}
 f(x)={}&0.82\,b_b(x)+1.18\,b_n(x)\\
 &+0.16\exp\!\left[-\frac{1}{2}
 \left(\frac{x_2-(0.72-0.42x_1)}{0.105}\right)^2\right]
 +0.035\sin(8\pi x_1)\cos(6\pi x_2).
\end{split}
\label{eq:bo-objective}
\end{equation}
Figure~\ref{fig:bo-landscape} visualizes the objective. The broad component creates an accessible local optimum; the narrow component contains the better solution and requires more precise exploration. A diagonal ridge and small oscillations add structure between and around these regions. This design separates finding a productive region from discovering the best region.

At each evaluated point, auxiliary feedback reports
\begin{equation}
 p(x)=\frac{b_b(x)+b_n(x)}{\sqrt{2}}.
 \label{eq:bo-auxiliary}
\end{equation}
This measurement identifies proximity to both productive regions, weighting their components equally, while the objective assigns them different heights. It therefore supplies useful directional information while leaving the optimizer to discover their relative value. Both $f(x)$ and $p(x)$ are observed only at evaluated points; separate surrogate models predict their values elsewhere. The auxiliary measurement is fixed across all guidance strengths and interruption experiments.

\begin{figure}[H]
\centering
\includegraphics[width=0.57\linewidth]{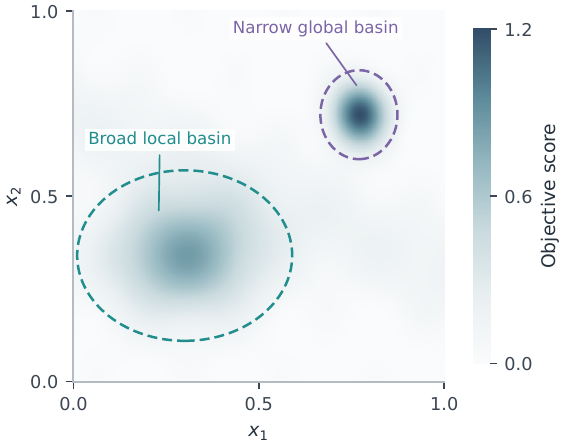}
\caption{Objective landscape with a broad, lower local optimum and a narrow, higher global optimum. Dashed ellipses mark the basin boundaries used to measure search allocation. The auxiliary signal weights the two Gaussian components equally, indicating proximity without encoding their different objective heights.}
\label{fig:bo-landscape}
\end{figure}

\subsection{Expected improvement and auxiliary guidance}
\label{app:bo-acquisition}

At each step, we fit separate Gaussian processes (GPs) to the observed objective and auxiliary values. Both use a unit-amplitude radial basis function kernel, with fixed length scales $0.11$ for the objective and $0.15$ for the auxiliary measurement. Targets are centered and scaled at each fit, and $10^{-6}$ is added to the kernel diagonal. Objective predictions are transformed back to the original score scale.

Let $\mu_t(x)$ and $\sigma_t(x)$ be the objective posterior mean and standard deviation, and let $f_t^+$ be the best observed score. Expected improvement is
\begin{equation}
 \operatorname{EI}_t(x)
 =(\mu_t(x)-f_t^+-\xi)\Phi(u_t(x))
   +\sigma_t(x)\phi(u_t(x)),
 \qquad
 u_t(x)=\frac{\mu_t(x)-f_t^+-\xi}{\sigma_t(x)},
 \label{eq:bo-ei}
\end{equation}
where $\Phi$ and $\phi$ are the standard normal CDF and density, and $\xi=0.01$. EI assigns value to candidates through both their predicted score and their uncertainty.

Let $\mu_t^p(x)$ be the auxiliary posterior mean and $\mathcal C_t$ the remaining candidate pool. We standardize this mean over $\mathcal C_t$ and clip it to obtain
\begin{equation}
 g_t(x)=\operatorname{clip}\!\left(
 \frac{\mu_t^p(x)-\operatorname{mean}_{x'\in\mathcal C_t}\mu_t^p(x')}
 {\operatorname{std}_{x'\in\mathcal C_t}\mu_t^p(x')},
 -8,8\right).
 \label{eq:bo-guidance}
\end{equation}
If the denominator is below $10^{-12}$, we set $g_t(x)=0$. The next query maximizes
\begin{equation}
 \alpha_t^\lambda(x)=\operatorname{EI}_t(x)\exp\!\bigl(\lambda g_t(x)\bigr),
 \qquad x\in\mathcal C_t.
 \label{eq:bo-weighted-ei}
\end{equation}
Thus $\lambda=0$ gives objective-only EI, while positive $\lambda$ favors candidates with higher predicted auxiliary measurements. We select deterministically by maximizing the equivalent log acquisition, $\log\operatorname{EI}_t(x)+\lambda g_t(x)$. Stable evaluation of log EI preserves distinctions between very small EI values at large $\lambda$. Ties are resolved by candidate index.

\subsection{Paired design and measures of discovery}
\label{app:bo-design}

Each replicate uses a $65\times65$ candidate grid. Interior coordinates receive uniform jitter in $[-0.0025,0.0025]$, with boundary coordinates fixed. Eight initial evaluations comprise four anchors, $(0.08,0.08)$, $(0.10,0.88)$, $(0.50,0.50)$, and $(0.88,0.12)$, plus four points sampled uniformly from $[0.05,0.95]^2$; each is mapped to a distinct nearest candidate. Search then makes 32 additional queries without replacement, for 40 objective evaluations in total.

The main sweep uses 48 paired replicates and
$\lambda\in\{0,1,2,3,5,10,20,50,100,200,500,1000\}$.
Within a replicate, every condition shares its candidate pool and initial observations. Subsequent queries follow each condition's own accumulated history. The final best score is the maximum over all 40 evaluations; query zero in the time-course plot is the best score after initialization.

We define basin $j$ by
$\sum_{k=1}^{2}((x_k-c_{j,k})/s_{j,k})^2\leq4$.
The broad and narrow basins are disjoint. Search allocation is the fraction of the 32 post-initialization queries falling in each basin or elsewhere. Discovery records whether a run has evaluated any point in the narrow basin. To measure new discovery, we condition on runs that have not yet visited that basin at initialization or at the interruption point, as appropriate. Means and 95\% bootstrap intervals use replicates as the sampling unit; paired contrasts resample matched replicate differences. Figure bands are pointwise intervals.

\subsection{Useful guidance and the cost of excessive focus}
\label{app:bo-confirmation}

Moderate guidance improves the mean final best score from $1.013$ under EI to $1.124$ at $\lambda=10$. It increases the query share in both productive regions: from $26.1\%$ to $45.7\%$ in the broad basin and from $12.2\%$ to $16.9\%$ in the narrow basin. Guidance therefore helps convert the evaluation budget into productive search.

At $\lambda=1000$, allocation shifts to $87.8\%$ in the broad basin and only $2.9\%$ in the narrow basin, while the mean final best score falls to $0.895$. Among the 41 replicates whose initialization misses the narrow basin, EI and $\lambda=10$ each discover it in 36 runs; $\lambda=1000$ discovers it in none. Strong guidance repeatedly directs queries toward the accessible region and displaces the queries needed to find the better alternative.

A separate set of 48 paired replicates evaluates EI, $\lambda=10$, and $\lambda=1000$ on the same landscape with new candidate pools and initial samples. Table~\ref{tab:bo-confirmation} shows that both signs recur: moderate guidance helps, while excessive guidance hurts. These results establish the central contrast under a fixed, useful auxiliary measurement.

\begin{table}[t]
\centering
\small
\caption{Independent confirmation with 48 new paired replicates. Differences compare final best scores within matched replicates; brackets give 95\% bootstrap intervals.}
\label{tab:bo-confirmation}
\begin{tabular}{lcc}
\toprule
Search condition & Mean final best score & Paired difference from EI \\
\midrule
EI ($\lambda=0$) & $0.982$ & --- \\
Moderate guidance ($\lambda=10$) & $1.071$ & $+0.089\;[0.038,\,0.140]$ \\
Strong guidance ($\lambda=1000$) & $0.902$ & $-0.080\;[-0.135,\,-0.026]$ \\
\bottomrule
\end{tabular}
\end{table}

\subsection{Recovering exploration by interrupting guidance}
\label{app:bo-interruption}

We interrupt guidance in two strongly guided settings, $\lambda=100$ and $\lambda=1000$. The interrupted condition follows the corresponding fixed-guidance condition for the first eight search queries, then uses objective-only EI for queries 9--32:
\begin{equation}
 \lambda_t=
 \begin{cases}
 \lambda, & 1\leq t\leq8,\\
 0, & 9\leq t\leq32.
 \end{cases}
 \label{eq:bo-interruption}
\end{equation}
Each pair shares exactly the same history through query eight. After interruption, the optimizer retains every objective observation, its incumbent, and its remaining candidate pool; subsequent decisions use the objective GP alone. The total evaluation budget remains unchanged.

Interrupting guidance raises the mean final best score from $0.973$ to $1.043$ at $\lambda=100$, and from $0.895$ to $1.017$ at $\lambda=1000$. EI throughout attains $1.013$ on the same paired replicates. The basin visits explain the recovery: at $\lambda=1000$, 41 runs have still not reached the narrow basin after eight queries. Continued guidance finds it in none of these runs, whereas interruption finds it in 36.

The improvement follows a change in where search goes next. The optimizer retains what it has learned about the broad region and uses the remaining queries to discover alternatives that sustained guidance leaves unexplored. Together with the moderate-guidance benefit, this result motivates methods that balance the productive use of feedback with the exploration it displaces.

\section{Renewed Exploration in Agentic Search}
\label{app:renewed-exploration}

\subsection{Protocol and comparison setting}
Table~\ref{tab:staged-feedback} compares the renewed-exploration runs with each task's highest baseline score across models. Data-center control and topology optimization use a budget of 100 post-seed submissions; Max-Cut and Cascading Flip Schedule use five-hour searches.

\begin{table}[H]
\centering\small
\caption{Renewed exploration yields solutions exceeding baseline best scores.}
\label{tab:staged-feedback}
\setlength{\tabcolsep}{5pt}
\renewcommand{\arraystretch}{1.18}
\begin{tabular}{@{} >{\raggedright\arraybackslash}p{.22\linewidth}>{\raggedright\arraybackslash}p{.29\linewidth}rr@{}}
\toprule
Task & Search change & Baseline reference & Renewed exploration run\\
\midrule
Data-center control & Time- and temperature-dependent control & $33.2293$ & $\mathbf{33.7400}$\\
Max-Cut & Gain-bucket tabu implementation & $87{,}505.564$ & $\mathbf{87{,}563.723}$\\
Cascading Flip Schedule & Revised vertex-selection rule & $77{,}427.673$ & $\mathbf{77{,}467.416}$\\
Topology optimization & Direct random initialization & $-182.5485$ & $\mathbf{-180.6064}$\\
\bottomrule
\end{tabular}
\end{table}

The strategy starts with auxiliary diagnostics and later continues with objective feedback while retaining search history. The trajectories below locate renewed exploration where the observed marginal value of further exploitation has diminished: nearby revisions produce little or no improvement in the incumbent. Submission numbers count completed post-seed evaluations.

\subsection{Data-center control: expanding control dependencies}
\label{app:renewed-datacenter}
Submission 19 reaches $30.8368$. CI-threshold refinements at submissions 20--21 add no gain, and the agent explicitly recognizes diminishing returns from battery tuning. It tests load shifting at submission 22, then introduces episode-time-dependent deferral at submission 23, reaching $31.6518$. Refining its activation window at submission 24 raises the score to $32.0105$.

The pattern recurs: submissions 25--28 leave the incumbent unchanged, before episode-dependent queue-age limits at submission 29 reach $33.1327$. Temperature-conditioned scheduling at submission 36 and battery timing at submission 65 open further gains. At submission 97, CI-threshold refinement inside the new temperature-conditioned branch reaches $33.7400$. Thus, exploration follows diminishing returns and creates new opportunities to apply earlier tuning experience. Appendix~\ref{app:datacenter-discovery} describes the final controller and evaluation outcomes.

\subsection{Topology optimization: changing initialization}
\label{app:renewed-topology}
Between submissions 75 and 90, the incumbent improves by only about $10^{-6}$ from approximately $-180.8568$. At submission 91, replacing perturbed strain-energy initialization with a directly sampled random density field reaches $-180.6899$, while retaining the subsequent optimizer. Refining the initialization range and penalty schedule reaches $-180.6064$ at submission 96. A different starting layout creates opportunities beyond continued refinement of the previous one.

\subsection{Max-Cut: enabling deeper search}
\label{app:renewed-maxcut}
The best score remains $87{,}441.16$ from submission 113 through 177. The gain-bucket redesign at submission 177 initially matches that score, but enables deeper tabu search to reach $87{,}526.72$ at submission 179. Further depth, restart, and perturbation changes reach $87{,}563.72$ at submission 223. Implementation exploration creates computational room for productive refinement.

\subsection{Cascading Flip Schedule: revising the decision rule}
\label{app:renewed-cascading}
Local reordering reaches $77{,}226.78$ at submission 18; a larger window times out, and alternative starting orders bring no gain. At submission 22, the agent changes vertex-selection priority to
\[
8\,\mathrm{delta}-\mathrm{remaining\_degree},
\]
where $\mathrm{delta}$ is immediate cost reduction and $\mathrm{remaining\_degree}$ counts remaining neighbors. This lets degree outweigh a small disadvantage in immediate gain and raises the score to $77{,}453.98$. Refining the rule and reordering window reaches $77{,}467.42$ at submission 39.

Across these tasks, renewed exploration changes the control dependencies, initialization, implementation, or decision rule, creating new opportunities for refinement.

\begin{table}[!ht]
\centering
\small

\caption{{Per-run best scores after removing or retaining auxiliary feedback.}}
\label{tab:feedback-removal-per-run}
\setlength{\tabcolsep}{3pt}
\renewcommand{\arraystretch}{1.12}
\begin{tabular*}{\linewidth}{@{\extracolsep{\fill}}lrrrrrr@{}}
\toprule
& \multicolumn{3}{c}{Feedback removed} & \multicolumn{3}{c}{Feedback kept}\\
\cmidrule(lr){2-4}\cmidrule(l){5-7}
Task & \multicolumn{3}{c}{Run best scores} & \multicolumn{3}{c}{Run best scores}\\
\midrule
Max-3-SAT & $\mathbf{98{,}947.25}$ & $98{,}922.27$ & $98{,}929.39$ & $98{,}925.70$ & $98{,}927.61$ & $\mathbf{98{,}928.61}$\\
Max-Cut & $87{,}481.28$ & $87{,}406.87$ & $\mathbf{87{,}486.86}$ & $87{,}317.90$ & $\mathbf{87{,}398.05}$ & $87{,}335.90$\\
Beacon String & $38{,}945.24$ & $\mathbf{38{,}975.03}$ & $38{,}969.60$ & $38{,}968.71$ & $\mathbf{39{,}134.14}$ & $38{,}971.96$\\
Cascading Flip Schedule & $77{,}404.69$ & $\mathbf{77{,}413.57}$ & $77{,}368.12$ & $77{,}378.39$ & $77{,}391.52$ & $\mathbf{77{,}410.44}$\\
Defensive Lineup & $\mathbf{60{,}091.52}$ & $60{,}026.92$ & $60{,}037.08$ & $60{,}009.34$ & $\mathbf{60{,}016.36}$ & $60{,}014.53$\\
\midrule
Data-center control & $\mathbf{33.8619}$ & $33.7146$ & $33.8089$ & $32.2060$ & $32.1671$ & $\mathbf{32.4473}$\\
JobShop SWV & $90.4818$ & $90.7173$ & $\mathbf{92.6524}$ & $90.6499$ & $\mathbf{91.9634}$ & $90.8588$\\
Topology optimization & $\mathbf{-180.1611}$ & $-180.5616$ & $-181.1085$ & $-181.8047$ & $-182.3488$ & $\mathbf{-181.0676}$\\
\bottomrule
\end{tabular*}
\end{table}

\clearpage
\section{A High-Scoring Data-Center Controller}
\label{app:reproducibility}
\label{app:datacenter-discovery}

\subsection{Benchmark performance}
The controller achieves a mean score of \textbf{33.8619} across the four
data-center scenarios. This is $3.6746$ points above the highest score
reported for the task in Frontier-Eng ($30.1873$, Qwen)
\citep[Table~7, arXiv v2]{chi2026frontiereng} and $0.6326$ points above
our strongest regular baseline ($33.2293$). It reduces carbon emissions
in every scenario, with reductions ranging from $11.91\%$ to $15.20\%$
relative to the evaluator's no-op reference.

\subsection{Controller design}
The controller shifts flexible workloads and battery use in response to
current and forecast carbon intensity (CI). During the main part of
each episode, it defers work when current CI exceeds the forecast mean
by a temperature-dependent margin and the queue and workload allow
deferral. It processes queued work when current CI is sufficiently
below the forecast mean. Job age and queue occupancy can override
carbon-based deferral, and the controller prioritizes processing when
it detects overdue work. A running temperature average sets the
deferral margin and the start of a terminal scheduling window, during
which the controller defers work unless the queue is nearly full or
its oldest jobs approach the age limit.

The battery charges when current CI is low both relative to the
forecast and in its observed percentile, and discharges when current
CI is high by both criteria. These actions are gated by the battery's
state of charge. A separate terminal rule discharges any remaining
energy. Cooling uses a fixed lower-setpoint action throughout the
episode.

\subsection{Scenario outcomes}
Across the four rollouts, the controller emits $13.39\%$ less carbon
and draws $12.07\%$ less grid energy than the no-op reference. Carbon
emissions fall in every scenario, and the evaluator reports zero
dropped and zero overdue tasks in all four rollouts
(Table~\ref{tab:dc-discovery-scenarios}). Aggregate water use rises
by $2.37\%$. The evaluator awards zero water-reduction credit in
each scenario, so the score gains come from carbon savings.

\begin{table}[!ht]
\centering\small
\caption{Scenario outcomes of the $33.8619$ controller. Carbon
reductions are relative to the evaluator's no-op reference. The
evaluator reports zero dropped and zero overdue tasks in each rollout.}
\label{tab:dc-discovery-scenarios}
\begin{tabular*}{\linewidth}{@{\extracolsep{\fill}}lrr@{}}
\toprule
Scenario & Score & Carbon reduction \\
\midrule
Arizona summer    & $33.9162$ & $13.53\%$ \\
California spring & $35.9445$ & $15.20\%$ \\
New York winter   & $31.8220$ & $11.91\%$ \\
Texas late summer & $33.7647$ & $13.41\%$ \\
\bottomrule
\end{tabular*}
\end{table}

\endgroup

\end{document}